\documentclass[11pt]{article}
\usepackage[margin=1in]{geometry}
\usepackage[export]{adjustbox}
\usepackage{times}
\usepackage[authoryear,round]{natbib}
\setcitestyle{citesep={;},aysep={,},yysep={;}}
\usepackage[font=small,labelfont=it,labelsep=period]{caption}
\usepackage{microtype}
\usepackage{graphicx}
\usepackage{booktabs}
\usepackage{enumitem}

\usepackage{hyperref}
\usepackage{xurl} %

    \hypersetup{pdftitle={A Complete Characterization of Risk Functionals for Conformal Risk Control}, pdfauthor={Boris Feldman, Kay Giesecke, Stefan Weber}, pdfkeywords={conformal risk control, exchangeability, risk measures, quasi-convexity, distortion risk measures}}

\usepackage{amsmath}
\usepackage{amssymb}
\usepackage{mathtools}
\usepackage{amsthm}

\usepackage[capitalize, nameinlink]{cleveref}

\theoremstyle{plain}
\newtheorem{theorem}{Theorem}[section]
\newtheorem{proposition}[theorem]{Proposition}
\newtheorem{lemma}[theorem]{Lemma}
\newtheorem{corollary}[theorem]{Corollary}

\theoremstyle{definition}
\newtheorem{definition}[theorem]{Definition}
\newtheorem{example}[theorem]{Example}

\theoremstyle{remark}

\crefname{conjecture}{Conjecture}{Conjectures}

\numberwithin{equation}{section}

\begin{document}

\title{A Complete Characterization of Risk Functionals for Conformal Risk Control}
\author{Boris Feldman\textsuperscript{1} \quad Kay Giesecke\textsuperscript{1} \quad Stefan Weber\textsuperscript{2}\\[1.5ex]
  \small \textsuperscript{1}Hasso Plattner Institute, Potsdam, Germany\\[0.5ex]
  \small \textsuperscript{2}House of Insurance and Institute of Actuarial and Financial Mathematics,\\ \small Leibniz Universit\"at Hannover, Hannover, Germany\\[1ex]
  \footnotesize \texttt{boris.feldman@hpi.de}, \texttt{Kay.Giesecke@hpi.de}, \texttt{stefan.weber@insurance.uni-hannover.de}}
\date{\today}
\maketitle

\begin{abstract}
  We give a complete characterization of the risk functionals for which conformal risk control (CRC) is valid. For bounded losses, CRC calibrated with a monotone, weakly continuous risk functional is valid for every exchangeable sample and every risk limit at least the risk of zero loss if and only if the risk functional is quasi-convex under mixtures of loss distributions. Otherwise it fails at some risk limit on some exchangeable data, however large the calibration sample, and so does every rule that is asymptotically nonconservative on i.i.d.\ data. The criterion unifies the guarantees for the mean and quantiles, settles validity for a broader class of risk functionals and depends only on the risk functional, so it can be checked before collecting data. Sufficiency requires only lower semicontinuity, yielding valid calibration for quantiles, the entropic risk measure and expectiles. Among weakly continuous coherent risk measures, exactly the expectiles at levels of at least $1/2$ are valid, while the conditional value-at-risk and every other distortion risk measure with continuous distortion function that emphasizes large losses can fail at every risk limit between $0$ and $1$.
\end{abstract}

\section{Introduction}
\label{sec:introduction}
Conformal risk control \citep[CRC;][]{crc2024} calibrates a parameter $\lambda \in [0,1]$ of a predictor so that the expected loss of a new case stays below a risk limit $\alpha$, and it requires only exchangeable data. Larger values of $\lambda$ give riskier predictions. Let $L_1, \ldots, L_n$ be the loss functions of the calibration cases, nondecreasing and left-continuous in $\lambda$ with $L_i(0) = 0$ and values in $[0,1]$. CRC replaces the unknown loss of the test case by its upper bound $1$. With $\widehat{\mu}_\lambda$ the empirical measure of $L_1(\lambda), \ldots, L_n(\lambda)$ and $1$, each with weight $1/(n+1)$, it selects
\begin{equation}
  \label{eq:intro-rule}
  \widehat{\lambda} := \sup\{\lambda \in [0,1] \mid \mathcal{R}(\widehat{\mu}_\lambda) \leq \alpha\}
\end{equation}
with $\mathcal{R}$ the mean and $\sup\emptyset := 0$, which guarantees $\mathbb{E}[L_{n+1}(\widehat{\lambda})] \leq \alpha$ for the loss function $L_{n+1}$ of the test case. Many applications need risk measures that weight large losses more heavily than the mean \citep{snell2023,zollo2024,chen2025,yeh2025,eomersal2026,huang2026,kazemiesfeh2026,shi2026}. Rule \eqref{eq:intro-rule} is defined for every risk functional $\mathcal{R}$, and we call it the \emph{direct calibration rule}. We ask for which risk functionals it guarantees $\mathcal{R}(\mathrm{Law}(L_{n+1}(\widehat{\lambda}))) \leq \alpha$, as CRC does for the mean.

The choice of risk measure decides what the guarantee controls. If each case has two relevant labels and the loss is the fraction of them that the prediction set misses, the mean cannot distinguish a predictor that misses one label in every case from one that misses both labels in half of the cases. An expectile at a level above $1/2$ gives each unit of loss above the risk limit more weight than a unit below and prefers the first. Shortfall risks, which include expectiles, let the user set how much a loss below the risk limit offsets one above it, distortion risk measures set how much rare large losses count, and the conditional value-at-risk (CVaR) averages the losses in the worst chosen fraction of cases. Validity of the direct calibration rule is known case by case, for the mean and for quantiles, but not in general.

The proof of CRC uses the linearity of the mean. The direct calibration rule only sees distributions, so whatever replaces linearity must be a property of the risk functional that a law-invariant risk measure induces on loss distributions. The upper bound $1$ in $\widehat{\mu}_\lambda$ also makes the rule conservative in small samples, so a failure may only appear when $n$ is large.

A risk functional is quasi-convex under mixtures if every mixture of two loss distributions with risk at most $c$ has risk at most $c$, a condition on distributions that differs from the usual convexity of risk measures in the random loss \citep{svindland2013}. We show that, for monotone and weakly continuous risk functionals, the direct calibration rule is valid for every exchangeable sample, every sample size and every risk limit at least the risk of zero loss if and only if the risk functional is quasi-convex under mixtures (\cref{thm:main}). Mixtures enter because the guarantee averages over the data. If all cases come from one of two populations, picked at random, the rule asymptotically meets the risk limit within each population, but the law of the test loss is the mixture of the two. This mixture is the law of the losses pooled over many sites, such as hospitals, that each calibrate on their own data. If $\mathcal{R}$ is not quasi-convex, this mixture can have risk above $\alpha$ however large the calibration sample (\cref{prop:necessity}). With independent and identically distributed (i.i.d.)\ data the rule is asymptotically valid (\cref{prop:iid}), but it can exceed the risk limit at a fixed sample size (\cref{ex:cvar-iid}).

Our contributions are as follows.

\textbf{Complete characterization.} We prove that, for monotone and weakly continuous risk functionals, quasi-convexity under mixtures is necessary and sufficient for direct calibration, and that without it the failure persists in large samples and extends to every calibration rule that is asymptotically nonconservative on i.i.d.\ data (\cref{thm:main,prop:necessity,cor:nonconservative}). The guarantees of CRC and split conformal prediction are the cases of the mean and of quantiles. Sufficiency adapts a mixture argument of \citet{weber2006} and needs only lower semicontinuity, which covers quantiles.

\textbf{Classification of standard risk measures.} The characterization gives explicit validity criteria for standard risk measures (\cref{tab:examples}), drawing on results about convexity under mixtures from risk measure theory and decision theory \citep{weber2006,frittelli2014,foellmerweber2015,lacker2018,wangwu2025}. Shortfall risks, which include the entropic risk measure and expectiles \citep{neweypowell1987}, are valid, and their direct calibration rule is CRC applied to a transformed loss. Among weakly continuous coherent risk measures, exactly the expectiles at levels of at least $1/2$ are valid (\cref{prop:expectiles}, extending \citealp{weber2006,delbaen2016}). As the level grows, the expectile moves from the mean to the worst case, so users can choose how heavily large losses count. A distortion risk measure with continuous distortion function is valid if and only if its distortion function is convex (\cref{cor:distortion}, using \citealp{wangwu2025}). Such risk measures never exceed the mean, so the CVaR and every other continuous distortion risk measure that emphasizes large losses are excluded.

\textbf{Experiments.} In one model of prediction sets in which all cases come from one of two populations picked at random, the direct calibration rule fails by more than $0.01$ at some risk limit for $109$ of the $134$ non-convex distortion functions we test with $n = 1000$, by up to $0.022$ at the risk limit $0.2$ and $0.116$ at larger risk limits. At the risk limit $0.2$, few calibration cases hide the failure, and it grows as more are added, while in the two cases we follow, a population drawn for each case keeps the risk below the limit (\cref{sec:experiments}).

\section{Related work}
\label{sec:related}
\textbf{Conformal risk control beyond the mean.} CRC \citep{crc2024} controls the expected loss and, through indicator losses, quantiles of the loss, which contains the marginal coverage guarantee of split conformal prediction \citep{vovk2022,angelopoulosbates2023}. Extensions of CRC to other risk measures adapt the risk measure, the rule or the target. \citet{yeh2025} control the CVaR and other optimized certainty equivalents by fixing the cutoff in their variational representation (\citealp{bentalteboulle2007}; \citealp[Theorem~10]{rockafellaruryasev2002}) and applying CRC to the transformed loss. This controls an upper bound on the risk measure that is affine in the loss distribution, and minimizing over the cutoff instead gives the direct calibration rule for the CVaR, which is not valid by \cref{cor:distortion}. \citet{eomersal2026} write spectral risk measures as weighted means and apply weighted CRC with weights estimated on separate data. \citet{shi2026} also bound in expectation the risk of the empirical distribution of a batch of test losses, which for a single test case is the mean. \citet{chen2026cvar} control the empirical CVaR of an online sequence of realized losses through its variational representation, even for adversarial data. We keep the rule and characterize the risk functionals it controls.

\textbf{High-probability risk control.} High-probability bounds over i.i.d.\ calibration data cover the mean \citep{bates2021,ltt2025}, quantile-based and distortion risk measures \citep{snell2023,zollo2024} and optimized certainty equivalents \citep{huang2026,farzaneh2026}. \citet{chen2025} develop asymptotic bounds and discuss conservative finite-sample alternatives. Related guarantees concern finite test batches \citep{shi2026} or Monte Carlo certification of a spectral-risk envelope \citep{kazemiesfeh2026}. High-probability control of population risk evaluates the risk conditional on calibration data, so it can cover the CVaR without requiring convex acceptance sets under mixtures. The marginal guarantee of CRC evaluates risk at the test-loss distribution averaged over calibration and test data and requires only exchangeability.

\textbf{Convexity under mixtures.} \citet{weber2006} characterizes monetary risk measures with convex acceptance and rejection sets under mixtures, subject to regularity conditions, through shortfall representations; the coherent members are expectiles. He connects conditional and unconditional acceptability to closure under mixtures and shows that the CVaR violates this closure; see \citet{lacker2018}. \citet{frittelli2014} give dual representations for monotone, lower semicontinuous risk functionals that are quasi-convex under mixtures. \citet[Sections~7.5--8]{foellmerweber2015} review these characterizations and their use in elicitability theory. \citet{svindland2013} show that the mean is the only normalized, lower semicontinuous, law-invariant convex risk measure that is convex on distributions, while comonotonic ones such as the CVaR are concave on distributions. Elicitable functionals have convex level sets \citep{osband1985,gneiting2011,steinwart2014}, and, under mild conditions, a continuous scalar property can be multicalibrated if and only if it is elicitable \citep{noarovroth2023}. Among distortion risk measures with continuous distortion function, only the mean has convex level sets \citep{koupeng2016,wangziegel2015,wangwei2020}. The CVaR is not elicitable alone \citep{gneiting2011}, but is jointly elicitable with the VaR when the relevant quantile is unique \citep{fisslerziegel2016}. Among law-invariant coherent risk measures, only the expectiles are elicitable \citep{bellinibignozzi2015}; \citet{delbaen2016}, extending \citet{weber2006}, characterize the expectiles and the worst-case loss by convex level sets. \Cref{prop:expectiles} reaches the same conclusion from convex sublevel sets alone, which is all that direct calibration requires. In decision theory, quasi-convexity under mixtures has been characterized for rank-dependent functionals \citep{wakker1994,wangwu2025}. We show that, for weakly continuous risk measures, these results describe exactly the ones that the direct calibration rule can control.

\section{Setup}
\label{sec:setup}
Throughout, $\mathcal{P}(E)$ is the set of Borel probability measures on $E := [0,1]$ with the weak topology. For $\mu, \nu \in \mathcal{P}(E)$ we write $\mu \leq_{\mathrm{st}} \nu$ if $F_\mu \geq F_\nu$, where $F_\mu(x) := \mu([0,x])$, and $\delta_x$ is the point mass at $x$. \Cref{sec:measurability} collects further conventions and shows that all quantities below are measurable when $\mathcal{R}$ is monotone and lower semicontinuous.

\paragraph{Risk functionals.}
A \emph{risk functional} is a map $\mathcal{R} \colon \mathcal{P}(E) \to \mathbb{R}$, and $\mathcal{R}(\mu) \leq \alpha$ means that the loss distribution $\mu$ is acceptable under the risk limit $\alpha$. It is \emph{monotone} if $\mu \leq_{\mathrm{st}} \nu$ implies $\mathcal{R}(\mu) \leq \mathcal{R}(\nu)$, and lower semicontinuity and weak continuity refer to the weak topology. A law-invariant monetary risk measure $\rho$ on the bounded random variables of an atomless probability space \citep[Chapter~4]{foellmerschied2016}, in the sign convention for losses, induces a unique risk functional $\mathcal{R}_\rho$ with $\mathcal{R}_\rho(\mathrm{Law}(X)) = \rho(X)$, which is monotone, and $\rho$ is \emph{coherent} if it is also subadditive and positively homogeneous. For $v \colon \mathbb{R} \to \mathbb{R}$ continuous and strictly increasing with $v(0) = 0$, and a \emph{distortion function} $g \colon [0,1] \to [0,1]$, nondecreasing with $g(0) = 0$ and $g(1) = 1$, the risk functionals of the \emph{mean}, the \emph{shortfall risk} and the \emph{distortion risk measure} are
\begin{align}
  \mathrm{mean}(\mu) &:= \int_E x \,\mu(\mathrm{d}x) \,, \notag \\
  \mathcal{R}_v(\mu) &:= \inf\Bigl\{m \in \mathbb{R} \Bigm| \int v(x - m) \,\mu(\mathrm{d}x) \leq 0 \Bigr\} \,, \notag \\
  \mathcal{R}_g(\mu) &:= \int_0^1 g\bigl(\mu((x,1])\bigr) \,\mathrm{d}x \,. \label{eq:examples}
\end{align}
For $\tau \in (0,1)$, $v(u) = \tau u_+ - (1-\tau) u_-$ with $u_\pm := \max\{\pm u, 0\}$ gives the risk functional of the $\tau$-expectile $e_\tau$, and for $\beta \in (0,1)$, $g(p) = \min\{p/(1-\beta), 1\}$ gives that of the \emph{conditional value-at-risk} $\mathrm{CVaR}_\beta$, the mean of the largest losses, which together carry probability $1-\beta$.

A risk functional is \emph{quasi-convex} if $\mathcal{R}(t\mu + (1-t)\nu) \leq \max\{\mathcal{R}(\mu), \mathcal{R}(\nu)\}$ for all $\mu, \nu \in \mathcal{P}(E)$ and $t \in [0,1]$, that is, if all its \emph{sublevel sets} $A_c := \{\mu \in \mathcal{P}(E) \mid \mathcal{R}(\mu) \leq c\}$, the acceptance sets of risk measure theory, are convex.

\paragraph{Loss functions and calibration.}
A \emph{loss function} is a nondecreasing, left-continuous map $\ell \colon E \to E$ with $\ell(0) = 0$, and $\ell(\lambda)$ is the loss incurred at the parameter $\lambda$. We write $\mathcal{L}$ for the set of loss functions. The loss functions $L_1, \ldots, L_n$ of the calibration sample and $L_{n+1}$ of the test case are exchangeable random elements of $\mathcal{L}$ on a probability space $(\Omega, \mathcal{A}, \mathbb{P})$, for instance i.i.d.\ conditionally on a randomly drawn population.

\begin{example}[Prediction sets]
  \label[example]{ex:prediction-sets}
  Let each observation $Z_i = (X_i, Y_i)$ consist of a feature $X_i$ in a measurable space $\mathcal{X}$ and a nonempty set $Y_i$ of relevant labels from a finite set $\mathcal{Y}$. A measurable score function $s \colon \mathcal{X} \times \mathcal{Y} \to E$ is fitted on separate data before calibration and held fixed, and $C_\lambda(x) := \{y \in \mathcal{Y} \mid s(x,y) \geq \lambda\}$ is the set of labels reported for the feature $x$. It contains every label for $\lambda = 0$ and shrinks as $\lambda$ grows. For $z = (x, B)$ with a nonempty $B \subseteq \mathcal{Y}$, the fraction of relevant labels that are not reported,
  \begin{equation*}
    \ell_z(\lambda) := \frac{|B \setminus C_\lambda(x)|}{|B|} = \frac{1}{|B|} \sum_{y \in B} \mathbf{1}_{\{s(x,y) < \lambda\}} \,,
  \end{equation*}
  is a loss function in $\mathcal{L}$. If every observation has a single relevant label, $\ell_{Z_i}(\lambda)$ indicates that the prediction set $C_\lambda(X_i)$ misses it.
\end{example}

With the padded empirical measure $\widehat{\mu}_\lambda$, the direct calibration rule at the risk limit $\alpha$ selects
\begin{equation}
  \label{eq:direct-rule}
  \begin{aligned}
    \widehat{\lambda} &:= \sup\{\lambda \in E \mid \mathcal{R}(\widehat{\mu}_\lambda) \leq \alpha\} \,, \qquad \sup \emptyset := 0 \,, \\
    \widehat{\mu}_\lambda &:= \frac{1}{n+1} \Bigl( \sum_{i=1}^{n} \delta_{L_i(\lambda)} + \delta_1 \Bigr) \,,
  \end{aligned}
\end{equation}
and it is \emph{valid at the risk limit} $\alpha$ if $\mathcal{R}(\mathrm{Law}(L_{n+1}(\widehat{\lambda}))) \leq \alpha$, where the law is taken over both the calibration sample and the test case. Since losses are nonnegative and $\mathcal{R}$ is monotone, no rule achieves a risk limit below $\mathcal{R}(\delta_0)$, and we call the risk limits $\alpha \geq \mathcal{R}(\delta_0)$ \emph{admissible}.

\begin{definition}
  \label[definition]{def:direct-calibration}
  Let $\mathcal{R}$ be monotone and lower semicontinuous. We say that $\mathcal{R}$ \emph{admits direct calibration} if for every $n \geq 1$, every exchangeable sequence $L_1, \ldots, L_{n+1}$ of random elements of $\mathcal{L}$ and every admissible risk limit $\alpha \geq \mathcal{R}(\delta_0)$, the direct calibration rule \eqref{eq:direct-rule} is valid at the risk limit $\alpha$.
\end{definition}

\section{Characterization}
\label{sec:characterization}
The following theorem is our main result. It states that a monotone and weakly continuous risk functional admits direct calibration exactly when it is quasi-convex. For a sequence $(L_i)_{i \geq 1}$ we write $\widehat{\lambda}_n$ for the direct calibration rule \eqref{eq:direct-rule} computed from $L_1, \ldots, L_n$. The proofs of the results of this section are given in \cref{sec:proofs-characterization}.

\begin{theorem}
  \label{thm:main}
  Let $\mathcal{R} \colon \mathcal{P}(E) \to \mathbb{R}$ be monotone and weakly continuous. Then the following statements are equivalent.
  \begin{enumerate}[label=(\roman*)]
    \item $\mathcal{R}$ admits direct calibration.
    \item $\mathcal{R}$ is quasi-convex.
    \item For every exchangeable sequence $(L_i)_{i \geq 1}$ of random elements of $\mathcal{L}$ and every admissible risk limit $\alpha \geq \mathcal{R}(\delta_0)$,
    \begin{equation*}
      \limsup_{n \to \infty} \mathcal{R}\bigl(\mathrm{Law}(L_{n+1}(\widehat{\lambda}_n))\bigr) \leq \alpha \,.
    \end{equation*}
  \end{enumerate}
\end{theorem}

Condition (ii) concerns the risk functional alone and can be checked without reference to data or models. Condition (i) is a finite-sample guarantee, and condition (iii) only asks that the guarantee hold in the limit of large calibration samples. The equivalence of (i) and (iii) shows that, for a risk functional that is not quasi-convex, the failure of the direct calibration rule is not a small-sample effect: there is an exchangeable model in which the risk of the selected loss converges to a value strictly above $\alpha$ (\cref{prop:necessity}). The implication from (ii) to (i) holds for every monotone and lower semicontinuous risk functional (\cref{prop:sufficiency}), which covers the value-at-risk (\cref{sec:discussion}).

\paragraph{Idea of the proof.}
Suppose for a moment that the test loss function were known. Replacing $\delta_1$ by $\delta_{L_{n+1}(\lambda)}$ in \eqref{eq:direct-rule} gives the empirical measure $\widetilde{\mu}_\lambda$ of all $n+1$ losses, and replacing $\widehat{\mu}_\lambda$ by $\widetilde{\mu}_\lambda$ in \eqref{eq:direct-rule} gives an oracle threshold $\widetilde{\lambda}$. The proof of sufficiency rests on two facts. First, padding with the upper bound $1$ can only increase the risk, so the direct calibration rule is more conservative than the oracle, $\widehat{\lambda} \leq \widetilde{\lambda}$. Second, $\widetilde{\lambda}$ does not depend on the order of the $n+1$ loss functions. By exchangeability, the law of $L_{n+1}(\widetilde{\lambda})$ is therefore the average of the empirical measures $\widetilde{\mu}_{\widetilde{\lambda}}$ over the randomness of the sample (\cref{lem:exchangeability}). Each of these empirical measures has risk at most $\alpha$ by the definition of $\widetilde{\lambda}$ and lower semicontinuity, and quasi-convexity is exactly the property that allows us to pass from them to their average (\cref{lem:averages}). Necessity follows from a construction with two populations and loss functions $\lambda \mapsto \lambda x$ (\cref{prop:necessity}).

\subsection{Exchangeability and averages}
The first lemma expresses the law of the test loss at a symmetric threshold as an average of empirical measures. A map $\theta \colon \mathcal{L}^{n+1} \to E$ is \emph{symmetric} if $\theta(\ell_{\pi(1)}, \ldots, \ell_{\pi(n+1)}) = \theta(\ell_1, \ldots, \ell_{n+1})$ for every permutation $\pi$ of $\{1, \ldots, n+1\}$.

\begin{lemma}
  \label[lemma]{lem:exchangeability}
  Let $L_1, \ldots, L_{n+1}$ be exchangeable random elements of $\mathcal{L}$, let $\theta \colon \mathcal{L}^{n+1} \to E$ be measurable and symmetric, and set $\widetilde{\lambda} := \theta(L_1, \ldots, L_{n+1})$. Then for every bounded measurable function $f \colon E \to \mathbb{R}$,
  \begin{equation}
    \label{eq:exchangeability}
    \mathbb{E}\bigl[f(L_{n+1}(\widetilde{\lambda}))\bigr] = \mathbb{E}\Bigl[ \frac{1}{n+1} \sum_{i=1}^{n+1} f(L_i(\widetilde{\lambda})) \Bigr] \,.
  \end{equation}
\end{lemma}

The right-hand side of \eqref{eq:exchangeability} integrates $f$ against the empirical measure $\frac{1}{n+1} \sum_{i=1}^{n+1} \delta_{L_i(\widetilde{\lambda})}$ and averages over $\Omega$. The second lemma shows that a closed convex set of probability measures contains such averages of its elements.

\begin{lemma}
  \label[lemma]{lem:averages}
  Let $\mathcal{C} \subseteq \mathcal{P}(E)$ be convex and closed, and let $(\Xi_\omega)_{\omega \in \Omega}$ be a family in $\mathcal{P}(E)$ such that $\omega \mapsto \int f \,\mathrm{d}\Xi_\omega$ is measurable for every continuous $f \colon E \to \mathbb{R}$ and $\Xi_\omega \in \mathcal{C}$ for all $\omega$ outside a $\mathbb{P}$-null set. If $\nu \in \mathcal{P}(E)$ satisfies
  \begin{equation}
    \label{eq:barycenter}
    \int f \,\mathrm{d}\nu = \mathbb{E}\Bigl[ \int f \,\mathrm{d}\Xi \Bigr]
  \end{equation}
  for every continuous $f \colon E \to \mathbb{R}$, then $\nu \in \mathcal{C}$.
\end{lemma}

\Cref{lem:averages} is the static counterpart of a principle for dynamic risk measures: acceptability conditional on information implies unconditional acceptability when the acceptance set is closed under mixtures \citep[Theorem~4.2]{weber2006}, and the converse holds on sufficiently rich probability spaces \citep[Theorem~4.3]{weber2006}.

\subsection{Sufficiency}
Quasi-convexity suffices for direct calibration. The proof requires only lower semicontinuity of the risk functional, not weak continuity.

\begin{proposition}
  \label[proposition]{prop:sufficiency}
  Every monotone, lower semicontinuous and quasi-convex risk functional admits direct calibration.
\end{proposition}

\subsection{Necessity}
The converse uses a simple model: two populations and loss functions that are linear in the parameter. In each population the direct calibration rule eventually selects the riskiest parameter, but the guarantee concerns the marginal law of the test loss, which is the mixture of the two populations.

\begin{proposition}
  \label[proposition]{prop:necessity}
  Let $\mathcal{R}$ be monotone and weakly continuous, and let $\mu, \nu \in \mathcal{P}(E)$, $t \in (0,1)$ and $\alpha \in \mathbb{R}$ satisfy
  \begin{equation}
    \label{eq:violation}
    \max\{\mathcal{R}(\mu), \mathcal{R}(\nu)\} < \alpha < \mathcal{R}(t\mu + (1-t)\nu) \,.
  \end{equation}
  Then $\alpha$ is admissible, and there is an exchangeable sequence $(L_i)_{i \geq 1}$ of random elements of $\mathcal{L}$ such that the direct calibration rule at the risk limit $\alpha$ satisfies
  \begin{equation*}
    \lim_{n \to \infty} \mathcal{R}\bigl(\mathrm{Law}(L_{n+1}(\widehat{\lambda}_n))\bigr) = \mathcal{R}(t\mu + (1-t)\nu) > \alpha \,.
  \end{equation*}
\end{proposition}

\Cref{prop:necessity} shows that the class of models in \cref{thm:main} can be restricted considerably: loss functions of the form $\lambda \mapsto \lambda x$ and two populations already detect every failure of quasi-convexity, as do prediction sets (\cref{cor:prediction-sets}).

\paragraph{Other calibration rules.}
The failure is not caused by the particular padding in \eqref{eq:direct-rule}. A more cautious rule could add several losses at the upper bound~$1$, or require the padded risk to stay below $\alpha - \varepsilon_n$ for a margin $\varepsilon_n > 0$. If such changes vanish as $n$ grows, the failure remains, because within each population of \cref{prop:necessity} the loss functions are i.i.d.\ and the loss at $\lambda = 1$ has risk below~$\alpha$. A rule that eventually selects $\lambda = 1$ on such data selects it in both populations, and the test loss again follows the mixture of the two. We call a family of calibration rules $h_{n,\alpha} \colon \mathcal{L}^n \to E$ (\cref{sec:measurability}), one for each $n$ and admissible $\alpha$, \emph{asymptotically nonconservative} if, for every i.i.d.\ sequence $V_1, V_2, \ldots$ of random variables in $E$ with $\mathcal{R}(\mathrm{Law}(V_1)) < \alpha$ and the loss functions $L_i(\lambda) := \lambda V_i$,
\begin{equation}
  \label{eq:nonconservative}
  h_{n,\alpha}(L_1, \ldots, L_n) \to 1 \quad \text{in probability as } n \to \infty \,.
\end{equation}
This asks only that the rule eventually use the largest parameter on linear loss functions that are safe there. The direct calibration rule does so by Step~1 of the proof of \cref{prop:necessity}, and so do the two variants above with $k_n$ added losses and $k_n/n \to 0$, or with $\varepsilon_n \to 0$.

\begin{corollary}
  \label[corollary]{cor:nonconservative}
  Let $\mathcal{R}$ be monotone and weakly continuous. An asymptotically nonconservative family of calibration rules that is valid for every $n$, every exchangeable sample and every admissible risk limit exists if and only if $\mathcal{R}$ is quasi-convex.
\end{corollary}

If $\mathcal{R}$ is quasi-convex, the direct calibration rule is such a family. If it is not, every family that is valid on all exchangeable data stays away from $\lambda = 1$ with a probability that does not tend to zero on some i.i.d.\ data where $\lambda = 1$ is safe, as do the constant rule $\widehat{\lambda} = 0$ and the upper bounds in \cref{sec:conclusion}.

\section{Discussion}
\label{sec:discussion}
\Cref{thm:main} reduces the question whether the direct calibration rule is valid to a property of the risk functional on distributions. We check this property for common risk functionals (\cref{tab:examples}), discuss i.i.d.\ data and the scope of the characterization. Proofs and further examples are in \cref{sec:proofs-discussion}.

\subsection{Which risk functionals admit direct calibration?}
\begin{table}[t]
  \caption{Common risk functionals and the direct calibration rule. A half-space is a set $\{\mu \mid \int f \,\mathrm{d}\mu \leq c\}$ with $f$ bounded and lower semicontinuous; such sets are closed and convex. Shortfall risks and distortion risk measures induce $\mathcal{R}_v$ and $\mathcal{R}_g$ in \eqref{eq:examples}; shortfall risks include the entropic risk measure and expectiles. Spectral risk measures are the distortion risk measures with continuous concave $g$; the last row excludes the mean.}
  \label{tab:examples}
  \centering
  \small
  \begin{tabular}{@{}lll@{}}
    \toprule
    Risk functional & Sublevel sets & Direct calibration \\
    \midrule
    mean & half-spaces & valid (CRC) \\
    $\mathrm{VaR}_\beta$ & half-spaces & valid (split conformal) \\
    shortfall, e.g.\ expectile & half-spaces & valid \\
    $\mathcal{R}_g$, $g$ continuous & convex iff $g$ convex & valid iff $g$ convex \\
    spectral, e.g.\ $\mathrm{CVaR}_\beta$ & not convex & not valid \\
    \bottomrule
  \end{tabular}
\end{table}

\paragraph{Mean, value-at-risk and shortfall risks.}
The mean, the value-at-risk $\mathrm{VaR}_\beta(\mu) := \inf\{x \in E \mid F_\mu(x) \geq \beta\}$ with $\beta \in (0,1)$, and the shortfall risks $\mathcal{R}_v$ (\citealp{foellmerschied2002}; \citealp{weber2006}; \citealp[Section~4.9]{foellmerschied2016}) have closed half-spaces as sublevel sets, and all except the value-at-risk are weakly continuous. By \cref{prop:sufficiency}, which needs only lower semicontinuity, all of them admit direct calibration. For the mean the rule is CRC. For $\mathrm{VaR}_\beta$ and $\alpha \in [0,1)$ it selects the largest $\lambda$ with $|\{i \leq n \mid L_i(\lambda) \leq \alpha\}| \geq \beta(n+1)$, or $0$ if there is none, and it guarantees $\mathbb{P}(L_{n+1}(\widehat{\lambda}) \leq \alpha) \geq \beta$. This is the quantile risk control of CRC \citep{crc2024}, and for the single-label loss of \cref{ex:prediction-sets} and $\alpha = 0$ it is the split conformal prediction set with marginal coverage $\beta$ \citep{vovk2022,angelopoulosbates2023}. For $\mathcal{R}_v$ the rule selects the largest $\lambda$ with $\sum_{i=1}^{n} v(L_i(\lambda) - \alpha) + v(1 - \alpha) \leq 0$, or $0$ if there is none. The choice $v(u) = u$ gives the mean, the choice $v(u) = e^{\gamma u} - 1$ with $\gamma > 0$ gives the risk functional $\frac{1}{\gamma} \log \int e^{\gamma x} \,\mu(\mathrm{d}x)$ of the entropic risk measure, and the $\tau$-expectile \citep{neweypowell1987} is a coherent risk measure for $\tau \geq 1/2$ \citep[Proposition~6]{bellini2014}.

\paragraph{Coherent risk measures.}
Besides the expectiles at levels $\tau \geq 1/2$, the \emph{worst-case loss} $\rho(X) = \operatorname{ess\,sup} X$ is coherent. Its risk functional $\mathcal{R}_\rho(\mu) = \max \operatorname{supp} \mu$ has closed and convex sublevel sets but is not weakly continuous. The next result shows that no other coherent risk measure has a quasi-convex risk functional.

\begin{proposition}
  \label[proposition]{prop:expectiles}
  Let $\rho$ be a law-invariant coherent risk measure. Then $\mathcal{R}_\rho$ is quasi-convex if and only if $\rho = e_\tau$ for some $\tau \in [1/2,1)$ or $\rho$ is the worst-case loss. In particular, if $\mathcal{R}_\rho$ is weakly continuous, then $\mathcal{R}_\rho$ admits direct calibration if and only if $\rho = e_\tau$ for some $\tau \in [1/2,1)$.
\end{proposition}
This weakens the convex level sets in the characterizations of \citet{weber2006} and \citet{delbaen2016} to convex sublevel sets. Higher levels give tighter tail bounds (\cref{sec:proofs-discussion}) but cost calibration data. Even if all calibration losses are $0$, the padded empirical measure $\frac{n}{n+1}\delta_0 + \frac{1}{n+1}\delta_1$ has $\tau$-expectile $\tau/(\tau + n(1-\tau))$, so the rule selects $\widehat{\lambda} = 0$ for all data unless $n \geq \tau(1-\alpha)/(\alpha(1-\tau))$, which at $\alpha = 0.2$ means $n \geq 36$ for $\tau = 0.9$ and $n \geq 396$ for $\tau = 0.99$, and for the worst-case loss, the limit as $\tau \to 1$, the rule always selects $\widehat{\lambda} = 0$ when $\alpha < 1$.

\paragraph{Distortion risk measures.}
For $\mathcal{R}_g$ in \eqref{eq:examples}, the identity $g(p) = p$ gives the mean, $g(p) = \mathbf{1}_{\{p > 1-\beta\}}$ gives $\mathrm{VaR}_\beta$ \citep[Section~4.6]{foellmerschied2016}, and continuous concave $g$ correspond to the spectral risk measures \citep{acerbi2002}. For continuous $g$, $\mathcal{R}_g$ is monotone and weakly continuous. A convex $g$ makes $\mathcal{R}_g$ convex on $\mathcal{P}(E)$, hence quasi-convex, and satisfies $g(p) \leq p$, so $\mathcal{R}_g$ never exceeds the mean.

\begin{corollary}
  \label[corollary]{cor:distortion}
  Let $g$ be a continuous distortion function. Then $\mathcal{R}_g$ admits direct calibration if and only if $g$ is convex. In particular, for concave $g$, the risk functional $\mathcal{R}_g$ admits direct calibration if and only if $\mathcal{R}_g$ is the mean.
\end{corollary}

For the CVaR at level $\beta = 1/2$, the construction in the proof of \cref{cor:distortion} with $p = 1/4$ gives the following example.

\begin{example}[Conditional value-at-risk]
  \label[example]{ex:cvar-mixture}
  Let $\mu := \delta_{1/2}$ and $\nu := \frac{3}{4}\delta_0 + \frac{1}{4}\delta_1$. In the setting of \cref{ex:prediction-sets} with two relevant labels, $\mu$ describes a predictor that always misses one of them and $\nu$ one that misses both with probability $1/4$ and none otherwise. Both have $\mathrm{CVaR}_{1/2}$ equal to $1/2$, since the worst half of the cases has mean loss $1/2$. In the mixture $\frac{1}{2}(\mu + \nu)$ the worst half of the cases consists of mass $1/8$ at loss $1$ and mass $3/8$ at loss $1/2$, so $\mathrm{CVaR}_{1/2}(\frac{1}{2}(\mu + \nu)) = 5/8$. By \cref{prop:necessity}, for every $\alpha \in (1/2, 5/8)$ there is an exchangeable sequence of loss functions for which the conditional value-at-risk of the selected loss converges to $5/8$.
\end{example}
By \cref{cor:every-limit}, for every continuous distortion function that is not convex and every weakly continuous coherent risk measure other than the expectiles, the direct calibration rule fails at every risk limit $\alpha \in (0,1)$ for some exchangeable data, however large the calibration sample.

\subsection{Independent and identically distributed data}
The models in \cref{prop:necessity} draw the data from one of two populations. If instead the loss functions are i.i.d., the rule is asymptotically valid.

\begin{proposition}
  \label[proposition]{prop:iid}
  Let $\mathcal{R}$ be monotone and weakly continuous, let $(L_i)_{i \geq 1}$ be i.i.d.\ random elements of $\mathcal{L}$, and let $\alpha \geq \mathcal{R}(\delta_0)$. Then
  \begin{equation*}
    \limsup_{n \to \infty} \mathcal{R}\bigl(\mathrm{Law}(L_{n+1}(\widehat{\lambda}_n))\bigr) \leq \alpha \,,
  \end{equation*}
  and almost surely the same holds for the conditional law of $L_{n+1}(\widehat{\lambda}_n)$ given $L_1, \ldots, L_n$.
\end{proposition}

With a single population the padded empirical measures converge to a deterministic limit, and only the fluctuations of $\widehat{\lambda}_n$ mix the law of the selected loss, while with a random population, as in \cref{prop:necessity}, the mixing over populations persists. At a fixed sample size the fluctuations alone can produce an excess risk. For $\mathrm{CVaR}_{1/2}$, i.i.d.\ loss functions $\lambda V_i$ with $\mathbb{P}(V_i = 1) = \mathbb{P}(V_i = 0) = 1/2$, $\alpha = 1/2$ and $n = 99$, the selected loss has risk $0.5097$ (\cref{ex:cvar-iid}).

\subsection{Scope of the characterization}
Neither the quantifier over the risk limit in \cref{def:direct-calibration} nor weak continuity can be dropped from \cref{thm:main}. Validity at one risk limit does not imply quasi-convexity: for $\mathcal{R}(\mu) := \min\{\mathrm{mean}(\mu), \frac14 + \int (x - \frac12)_+ \,\mu(\mathrm{d}x)\}$ the direct calibration rule at the risk limit $\frac14$ coincides with CRC and is valid, yet $\mathcal{R}$ is not quasi-convex, so by \cref{thm:main} the rule fails at some other risk limit (\cref{ex:single-level}). Without weak continuity, the atom at $1$ in every padded empirical measure can hide a failure of quasi-convexity, and the average of the mean and the worst-case loss, a coherent risk measure whose risk functional is not quasi-convex, admits direct calibration (\cref{ex:continuity}).

\section{Numerical experiments}
\label{sec:experiments}
By \cref{cor:distortion}, for every continuous distortion function that is not convex there are exchangeable data for which the direct calibration rule fails. These data are constructed from the risk functional, and the failure is shown in the limit of large samples (\cref{prop:necessity}). We fix one model of prediction sets for all distortion functions and ask for which distortion functions and risk limits the rule fails in it, by how much, and from which sample size on.

\subsection{Design of the experiments}
\begin{figure*}[t]
  \centering
  \includegraphics[max width=\textwidth]{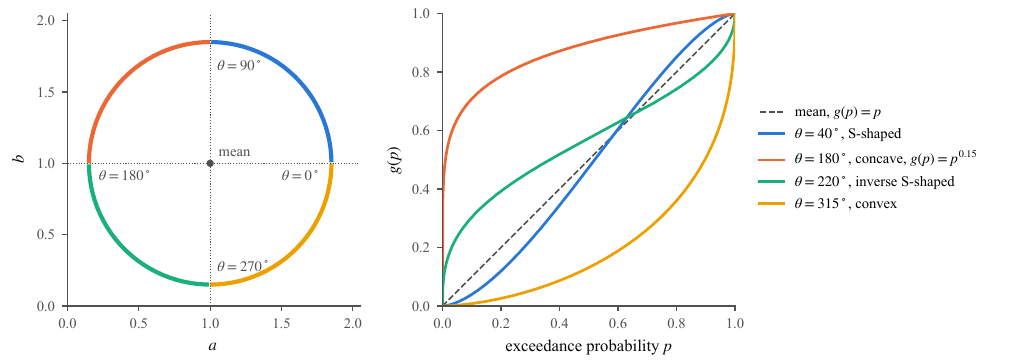}
  \caption{The distortion functions $g_\theta$. Left: the Beta parameters \eqref{eq:beta-circle}, colored by the shape of $g_\theta$. Right: one distortion function of each shape. The dashed diagonal is the identity, for which $\mathcal{R}_g$ is the mean.}
  \label{fig:family}
\end{figure*}

\paragraph{Risk functionals.}
We let the distortion function pass continuously between convex and non-convex shapes. The CDFs $g_\theta$ of the Beta distributions with parameters
\begin{equation}
  \label{eq:beta-circle}
  (a, b) = (1 + 0.85\cos\theta,\; 1 + 0.85\sin\theta) \,,
\end{equation}
$\theta \in [0^\circ, 360^\circ)$, form such a family. The circle is centered at $(1,1)$, the parameters of the uniform distribution, whose CDF is the identity and gives the mean. Along the circle, $g_\theta$ is convex for $\theta \in \{0^\circ\} \cup [270^\circ, 360^\circ)$, S-shaped (convex, then concave) for $\theta \in (0^\circ, 90^\circ)$, concave for $\theta \in [90^\circ, 180^\circ]$ and inverse S-shaped (concave, then convex) for $\theta \in (180^\circ, 270^\circ)$, see \cref{fig:family}. Since $g_\theta$ is continuous, \cref{cor:distortion} shows that $\mathcal{R}_{g_\theta}$ admits direct calibration if and only if $g_\theta$ is convex.

\begin{figure}[t]
  \centering
  \includegraphics[max width=\textwidth]{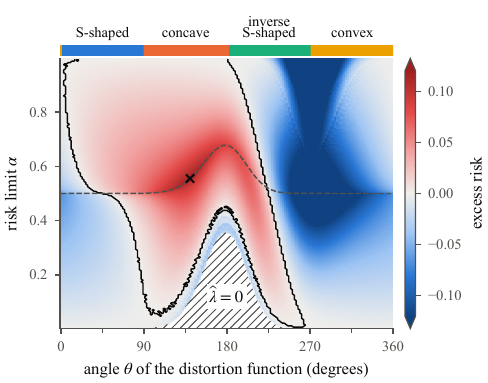}
  \caption{Excess risk $\Delta_{1000}(\theta, \alpha)$ for $\theta = 0^\circ, 2^\circ, \ldots, 358^\circ$ (horizontal axis, with the shape of $g_\theta$ in the bar on top) and $\alpha = 0.005, 0.010, \ldots, 0.995$ (vertical axis). The rule fails where the excess risk is positive (red) and is valid where it is negative (blue), and the black curve separates the two regions. In the hatched region $\alpha < c_{1000}$, and the rule selects $\widehat{\lambda}_{1000} = 0$ for all data. The dashed curve is $\alpha = (1 + c_{1000})/2$ (\cref{sec:interpretation}). The cross marks the largest excess risk.}
  \label{fig:excess-map}
\end{figure}

\begin{figure}[t]
  \centering
  \includegraphics[max width=\textwidth]{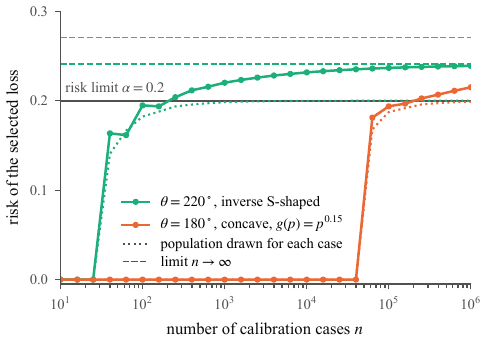}
  \caption{Risk of the selected loss at the risk limit $\alpha = 0.2$ as a function of the number $n$ of calibration cases, at $26$ sample sizes from $10$ to $10^6$ equally spaced on a logarithmic scale, for $g_{220^\circ}$ and $g_{180^\circ}(p) = p^{0.15}$, with one population for all cases (solid) and a population drawn for each case (dotted). The rule fails where the risk lies above the grey line at $0.2$. The dashed lines are the limits as $n \to \infty$ for one population.}
  \label{fig:sample-size}
\end{figure}

\paragraph{Data.}
We use the prediction sets of \cref{ex:prediction-sets} for cases with two relevant labels, whose scores we denote by $S_{i,1}$ and $S_{i,2}$, so that
\begin{equation*}
  L_i(\lambda) = \tfrac12 \bigl( \mathbf{1}_{\{S_{i,1} < \lambda\}} + \mathbf{1}_{\{S_{i,2} < \lambda\}} \bigr) \,.
\end{equation*}
A population $J \in \{A, B\}$ is drawn with $\mathbb{P}(J = A) = \mathbb{P}(J = B) = \frac12$, and given $J$ the score pairs $(S_{i,1}, S_{i,2})$, $i \geq 1$, are i.i.d.\ with
\begin{align*}
  (S_{i,1}, S_{i,2}) \mid J = A &\sim \mathrm{U}[0, 0.2] \otimes \mathrm{U}[0.8, 1] \,, \\
  S_{i,1} = S_{i,2} \mid J = B &\sim \mathrm{U}[0, 1] \,.
\end{align*}
In population $A$ one label of each case is hard to recognize and the other is easy, and in population $B$ both labels are equally hard. As in \cref{prop:necessity}, the loss functions are exchangeable but not independent. At $\lambda = \frac14$ the loss has the laws $\delta_{1/2}$ and $\frac34\delta_0 + \frac14\delta_1$ of \cref{ex:cvar-mixture} in the two populations. With a single relevant label every loss is $0$ or $1$, every monotone risk functional depends only on the probability of a miss, and the direct calibration rule is CRC at a transformed risk limit, so we use two labels.

\paragraph{Excess risk.}
We measure the \emph{excess risk}
\begin{equation}
  \label{eq:excess}
  \Delta_n(\theta, \alpha) := \mathcal{R}_{g_\theta}\bigl(\mathrm{Law}(L_{n+1}(\widehat{\lambda}_n))\bigr) - \alpha
\end{equation}
of the direct calibration rule for $\mathcal{R}_{g_\theta}$ at the risk limit $\alpha$ with $n$ calibration cases. The rule is valid at $\alpha$ if and only if $\Delta_n(\theta, \alpha) \leq 0$, and every $\alpha \geq 0$ is admissible. We compute $\Delta_n$ exactly, without simulation (\cref{sec:computation}). Every padded empirical measure \eqref{eq:direct-rule} has at least the risk $c_n := g_\theta(\frac{1}{n+1})$ that it has when all calibration losses are $0$, so for $\alpha < c_n$ the rule selects $\widehat{\lambda}_n = 0$ for all data.

\subsection{Results}
\paragraph{Distortion functions and risk limits.}
\Cref{fig:excess-map} shows $\Delta_{1000}(\theta, \alpha)$. Of the $134$ angles on the grid with $g_\theta$ not convex, $131$ fail at some risk limit of the grid, $109$ of them by more than $0.01$, and the three exceptions lie within $4^\circ$ of the convex arc. How far the selected loss exceeds the risk limit depends on the risk limit. At $\alpha = 0.1$, $33$ of the $134$ fail, by up to $0.009$, and at $\alpha = 0.2$, $44$ fail, by up to $0.022$. Over all risk limits the largest excess risk is $0.116$, at $\theta = 140^\circ$ and $\alpha = 0.555$, where the selected loss has risk $0.671$. Near the convex arc, S-shaped distortion functions fail only at large risk limits and inverse S-shaped ones only at small risk limits. Closer to the concave arc, both fail on both sides of $\alpha = \frac12$.

\paragraph{Sample size.}
\Cref{fig:sample-size} shows the risk $0.2 + \Delta_n(\theta, 0.2)$ of the selected loss for the inverse S-shaped $g_{220^\circ}$ and the concave $g_{180^\circ}(p) = p^{0.15}$. With few calibration cases the rule is valid. For $g_{220^\circ}$ the risk exceeds $0.2$ at every plotted sample size from $n = 251$ on and grows to $0.220$ at $n = 1000$ and $0.239$ at $n = 10^6$, against its limit $0.241$. For $g_{180^\circ}$ the rule selects $\widehat{\lambda}_n = 0$ up to $n \approx 4.6 \cdot 10^4$ and first fails at $n \approx 1.8 \cdot 10^5$, with risk $0.215$ at $n = 10^6$ and limit $0.271$. If every case draws its own population, so that the cases are i.i.d., the same rule stays below the risk limit at every plotted sample size and approaches it from below (dotted lines, exact up to $10^{-15}$, \cref{sec:computation}). In this model the failure therefore comes from the shared population.

\subsection{Interpretation}
\label{sec:interpretation}
\paragraph{Mixing.}
As $n \to \infty$, the conditional laws of the selected loss given $J = A$ and $J = B$ converge to laws $\nu_A$ and $\nu_B$ with risk $\alpha$ each, so the rule meets the risk limit within each population, and
\begin{equation*}
  \lim_{n \to \infty} \Delta_n(\theta, \alpha) = \mathcal{R}_{g_\theta}\bigl(\tfrac12 (\nu_A + \nu_B)\bigr) - \alpha \,.
\end{equation*}
The limiting excess risk is thus positive exactly when $\nu_A$ and $\nu_B$ violate quasi-convexity, as in \cref{prop:necessity}. For $g_{220^\circ}$ at $\alpha = 0.2$, the selected loss in the limit misses one label in $21\%$ of the cases of population $A$ and both labels in $3.1\%$ of the cases of population $B$. Each population meets the risk limit exactly, but the mixture has risk $0.241$, the limit in \cref{fig:sample-size}. For a law $\mu$ on $\{0, \frac12, 1\}$, \eqref{eq:examples} gives $\mathcal{R}_g(\mu) = \frac12 g(\mu(\{\frac12, 1\})) + \frac12 g(\mu(\{1\}))$. Mixing therefore averages the probabilities to which $g_\theta$ is applied, and it raises the risk above $\alpha$ when $g_\theta$ is concave between them. These probabilities are close to $0$ for small risk limits and close to $1$ for large ones. S-shaped $g_\theta$, which are concave near $1$, therefore fail at large risk limits, and inverse S-shaped ones, which are concave near $0$, at small risk limits. As $n \to \infty$, the larger the region in which $g_\theta$ is concave, the more risk limits fail.

\paragraph{Padding.}
In population $A$ all calibration losses equal $\frac12$ for $\lambda \in (0.2, 0.8]$, so the padded empirical measure has risk $(1 + c_n)/2$ there. The rule moves past $\lambda = 0.2$ only if $\alpha \geq (1 + c_n)/2$, the dashed curve in \cref{fig:excess-map}, instead of $\alpha > \frac12$ as in the limit. Below this curve the padding keeps the rule more conservative in population $A$, since for $\lambda \leq 0.2$ it adds at least $c_n/2$ to the risk, and for $\alpha < c_n$ the rule selects $\widehat{\lambda}_n = 0$. These effects vanish only as $c_n \to 0$, which is slow when $g_\theta$ rises steeply at $0$. For $g_{220^\circ}$ we have $c_{1000} = 0.06$, while for $g_{180^\circ}(p) = p^{0.15}$ we have $c_n = (n+1)^{-0.15}$, which is still $0.13$ at $n = 10^6$ and falls below $0.2$ only for $n \geq 4.6 \cdot 10^4$. For the risk functionals that weight rare large losses most, moderate sample sizes therefore understate the failure.

\paragraph{Summary.}
In one fixed model of prediction sets and with $1000$ calibration cases, the direct calibration rule fails by more than $0.01$ at some risk limit for $109$ of the $134$ distortion functions of the family \eqref{eq:beta-circle} on our grid that are not convex. The excess risk is up to $0.009$ at the risk limit $0.1$, $0.022$ at $0.2$ and $0.116$ at larger risk limits. At the risk limit $0.2$, few calibration cases hide the failure, which grows as cases are added and, for distortion functions that rise steeply at $0$, appears only with very many cases. When every case draws its own population, the same rule stays below this risk limit in \cref{fig:sample-size}, so the failure comes from the shared population.

\section{Conclusion}
\label{sec:conclusion}
We characterized the risk functionals for which the direct calibration rule of CRC is valid. For monotone and weakly continuous risk functionals these are exactly the ones that are quasi-convex under mixtures. The condition holds for the mean, the value-at-risk, shortfall risks, among coherent risk measures exactly for the expectiles at levels of at least $1/2$ and the worst-case loss, and among continuous distortion risk measures exactly for convex distortion functions. It fails for the conditional value-at-risk and every other spectral risk measure except the mean, and in that case the excess risk need not vanish as the calibration sample grows.

An upper bound restores validity. If $\mathcal{R}' \geq \mathcal{R}$ is monotone, lower semicontinuous and quasi-convex, then the direct calibration rule for $\mathcal{R}'$ is valid at every risk limit $\alpha \geq \mathcal{R}'(\delta_0)$ for $\mathcal{R}'$ and hence for $\mathcal{R}$. For the conditional value-at-risk, fixing the cutoff in the representation of \citet[Theorem~10]{rockafellaruryasev2002} gives such an upper bound \citep{yeh2025}. By \cref{cor:nonconservative}, every valid rule for a risk functional that is not quasi-convex is conservative on some i.i.d.\ data. How to choose upper bounds that lose little, and how to calibrate risk functionals for unbounded losses, where no upper bound is available for the padding, are questions for future work.

\section*{AI Disclosure Statement}
The research questions, conceptual framework, and scientific direction of this work originate with the authors. ChatGPT and Claude were used interactively to assist with literature searches, the articulation and development of these ideas, mathematical details, exposition, LaTeX, and verification code. The authors retain control of the claims and conclusions and take full responsibility for the mathematical results, their verification, and the final manuscript.

\bibliography{references}
\bibliographystyle{plainnat}

\newpage
\appendix

\section{Proofs for \cref{sec:characterization}}
\label[appendix]{sec:proofs-characterization}
This appendix contains the proofs of the results of \cref{sec:characterization}.

\begin{proof}[Proof of \cref{lem:exchangeability}]
  Fix $i \in \{1, \ldots, n+1\}$, let $\pi$ be the permutation that exchanges $i$ and $n+1$, and define $\Phi(\ell_1, \ldots, \ell_{n+1}) := f(\ell_{n+1}(\theta(\ell_1, \ldots, \ell_{n+1})))$. The map $\Phi$ is measurable by \cref{lem:measurability}(a). Since $\theta$ is symmetric, $\Phi(\ell_{\pi(1)}, \ldots, \ell_{\pi(n+1)}) = f(\ell_i(\theta(\ell_1, \ldots, \ell_{n+1})))$. Exchangeability gives $\mathbb{E}[\Phi(L_{\pi(1)}, \ldots, L_{\pi(n+1)})] = \mathbb{E}[\Phi(L_1, \ldots, L_{n+1})]$, that is, $\mathbb{E}[f(L_i(\widetilde{\lambda}))] = \mathbb{E}[f(L_{n+1}(\widetilde{\lambda}))]$. Averaging over $i$ gives \eqref{eq:exchangeability}.
\end{proof}

\begin{proof}[Proof of \cref{lem:averages}]
  Let $M(E)$ be the space of finite signed Borel measures on $E$ and $C(E)$ the space of continuous functions $f \colon E \to \mathbb{R}$, which separates points of $M(E)$. The weak topology on $\mathcal{P}(E)$ is the restriction of the topology $\sigma(M(E), C(E))$ generated by the maps $m \mapsto \int f \,\mathrm{d}m$, $f \in C(E)$, in which $\mathcal{P}(E)$ is closed. Hence $\mathcal{C}$ is closed in this topology and convex, and by the Hahn--Banach separation theorem \citep[Theorems~3.4(b) and~3.10]{rudin1991} it is the intersection of the half-spaces $\{m \mid \int f \,\mathrm{d}m \geq \kappa\}$ with $f \in C(E)$ and $\kappa \in \mathbb{R}$ that contain it. If such a half-space contains $\mathcal{C}$, then $\int f \,\mathrm{d}\Xi_\omega \geq \kappa$ for all $\omega$ outside a $\mathbb{P}$-null set, and \eqref{eq:barycenter} gives $\int f \,\mathrm{d}\nu \geq \kappa$. Hence $\nu \in \mathcal{C}$.
\end{proof}

\begin{proof}[Proof of \cref{prop:sufficiency}]
  Fix $n \geq 1$, an exchangeable sequence $L_1, \ldots, L_{n+1}$ of random elements of $\mathcal{L}$ and an admissible risk limit $\alpha \geq \mathcal{R}(\delta_0)$. For $\lambda \in E$ let
  \begin{equation*}
    \widetilde{\mu}_\lambda := \frac{1}{n+1} \sum_{i=1}^{n+1} \delta_{L_i(\lambda)} \qquad \text{and} \qquad \widetilde{\lambda} := \sup\{\lambda \in E \mid \mathcal{R}(\widetilde{\mu}_\lambda) \leq \alpha\} \,.
  \end{equation*}

  \emph{Step 1: $\widetilde{\lambda}$ is feasible.} Since $L_i(0) = 0$ for all $i$, we have $\widetilde{\mu}_0 = \delta_0$, and $\mathcal{R}(\delta_0) \leq \alpha$ because $\alpha$ is admissible. As in \cref{sec:measurability}, the set $\{\lambda \in E \mid \mathcal{R}(\widetilde{\mu}_\lambda) \leq \alpha\}$ is therefore an interval with left endpoint $0$. If $\widetilde{\lambda} > 0$, choose $\lambda_k$ in this interval with $\lambda_k \uparrow \widetilde{\lambda}$. By left-continuity, $L_i(\lambda_k) \to L_i(\widetilde{\lambda})$ for every $i$, so $\widetilde{\mu}_{\lambda_k} \to \widetilde{\mu}_{\widetilde{\lambda}}$ weakly, and lower semicontinuity gives $\mathcal{R}(\widetilde{\mu}_{\widetilde{\lambda}}) \leq \alpha$. Hence $\widetilde{\mu}_{\widetilde{\lambda}} \in A_\alpha$ on all of $\Omega$.

  \emph{Step 2: The law of $L_{n+1}$ at $\widetilde{\lambda}$.} The threshold $\widetilde{\lambda} = \theta(L_1, \ldots, L_{n+1})$ is a symmetric function of the $n+1$ loss functions, and $\theta$ is measurable by the argument in the proof of \cref{lem:measurability}(b), applied to the empirical measure of $n+1$ points without the atom at $1$. Let $\widetilde{\nu} := \mathrm{Law}(L_{n+1}(\widetilde{\lambda}))$ and $\Xi := \widetilde{\mu}_{\widetilde{\lambda}}$. By \cref{lem:exchangeability}, for every continuous $f$,
  \begin{equation*}
    \int f \,\mathrm{d}\widetilde{\nu} = \mathbb{E}\bigl[f(L_{n+1}(\widetilde{\lambda}))\bigr] = \mathbb{E}\Bigl[ \frac{1}{n+1} \sum_{i=1}^{n+1} f(L_i(\widetilde{\lambda})) \Bigr] = \mathbb{E}\Bigl[ \int f \,\mathrm{d}\Xi \Bigr] \,,
  \end{equation*}
  and $\int f \,\mathrm{d}\Xi$ is a random variable by \cref{lem:measurability}(a). The sublevel set $A_\alpha$ is convex because $\mathcal{R}$ is quasi-convex and closed because $\mathcal{R}$ is lower semicontinuous, and $\Xi \in A_\alpha$ by Step~1. \Cref{lem:averages} gives $\widetilde{\nu} \in A_\alpha$, that is, $\mathcal{R}(\widetilde{\nu}) \leq \alpha$.

  \emph{Step 3: Comparison of the direct calibration rule with $\widetilde{\lambda}$.} Since $L_{n+1}(\lambda) \leq 1$, we have $\widetilde{\mu}_\lambda \leq_{\mathrm{st}} \widehat{\mu}_\lambda$ and hence $\mathcal{R}(\widetilde{\mu}_\lambda) \leq \mathcal{R}(\widehat{\mu}_\lambda)$ for every $\lambda \in E$. Every $\lambda$ in the set in \eqref{eq:direct-rule} therefore belongs to the set defining $\widetilde{\lambda}$, and $\widehat{\lambda} \leq \widetilde{\lambda}$. This also holds if the set in \eqref{eq:direct-rule} is empty, since then $\widehat{\lambda} = 0$. As $L_{n+1}$ is nondecreasing, $L_{n+1}(\widehat{\lambda}) \leq L_{n+1}(\widetilde{\lambda})$, so $\mathrm{Law}(L_{n+1}(\widehat{\lambda})) \leq_{\mathrm{st}} \widetilde{\nu}$. Monotonicity of $\mathcal{R}$ and Step~2 give
  \begin{equation*}
    \mathcal{R}\bigl(\mathrm{Law}(L_{n+1}(\widehat{\lambda}))\bigr) \leq \mathcal{R}(\widetilde{\nu}) \leq \alpha \,. \qedhere
  \end{equation*}
\end{proof}

\Cref{prop:sufficiency} also follows from the control of multiple risks in CRC \citep{crc2024}, which allows infinitely many losses. A monotone, closed and convex acceptance set $A_\alpha$ is an intersection of half-spaces $\{\mu \mid \int f \,\mathrm{d}\mu \leq c\}$ with $f$ continuous and nondecreasing \citep[proof of Proposition~5.4(ii)]{frittelli2014}. Hence $\widehat{\mu}_\lambda \in A_\alpha$ if and only if CRC with the transformed losses $f \circ L_i$ and the risk limit $c$ accepts $\lambda$ for every such half-space, and the control of multiple risks gives $\mathbb{E}[f(L_{n+1}(\widehat{\lambda}))] \leq c$ for all of them at once, that is, $\mathrm{Law}(L_{n+1}(\widehat{\lambda})) \in A_\alpha$.

\begin{proof}[Proof of \cref{prop:necessity}]
  Since $\delta_0 \leq_{\mathrm{st}} \mu$, monotonicity gives $\mathcal{R}(\delta_0) \leq \mathcal{R}(\mu) < \alpha$, so $\alpha$ is admissible. On some probability space, let $J$ be a Bernoulli random variable with $\mathbb{P}(J = 1) = t$, let $V^1_1, V^1_2, \ldots$ be i.i.d.\ with law $\mu$, let $V^0_1, V^0_2, \ldots$ be i.i.d.\ with law $\nu$, and let all of these be independent. Set $V_i := V^J_i$ and $L_i(\lambda) := \lambda V_i$ for $\lambda \in E$. Each $L_i$ belongs to $\mathcal{L}$. Conditionally on $J$ the $V_i$ are i.i.d., so for every $m$ the law of $(V_1, \ldots, V_m)$ is $t \mu^{\otimes m} + (1-t) \nu^{\otimes m}$, which is invariant under permutations. Hence $(V_i)_{i \geq 1}$ and $(L_i)_{i \geq 1}$ are exchangeable, and every $V_i$ has law $t\mu + (1-t)\nu$.

  \emph{Step 1: The rule eventually selects $\lambda = 1$.} At $\lambda = 1$ the padded empirical measure is $\widehat{\mu}_{n,1} = \frac{1}{n+1}(\sum_{i=1}^n \delta_{V_i} + \delta_1)$. Its CDF differs from the empirical CDF $\widehat{F}_n(x) := \frac{1}{n}\sum_{i=1}^n \mathbf{1}_{\{V_i \leq x\}}$ by at most $\frac{1}{n+1}$ uniformly in $x$. On $\{J = 1\}$ the Glivenko--Cantelli theorem \citep[Theorem~19.1]{vandervaart1998}, applied to $V^1_1, V^1_2, \ldots$, gives $\sup_x |\widehat{F}_n(x) - F_\mu(x)| \to 0$ almost surely, so $\widehat{\mu}_{n,1} \to \mu$ weakly almost surely by the portmanteau theorem \citep[Lemma~2.2]{vandervaart1998}. Weak continuity gives $\mathcal{R}(\widehat{\mu}_{n,1}) \to \mathcal{R}(\mu) < \alpha$. In the same way $\mathcal{R}(\widehat{\mu}_{n,1}) \to \mathcal{R}(\nu) < \alpha$ almost surely on $\{J = 0\}$. Hence, almost surely, $\mathcal{R}(\widehat{\mu}_{n,1}) \leq \alpha$ and thus $\widehat{\lambda}_n = 1$ for all sufficiently large $n$. Dominated convergence gives $\mathbb{P}(\widehat{\lambda}_n \neq 1) \to 0$.

  \emph{Step 2: The selected loss follows the mixture.} On $\{\widehat{\lambda}_n = 1\}$ we have $L_{n+1}(\widehat{\lambda}_n) = V_{n+1}$. Hence for every Borel set $B \subseteq E$,
  \begin{equation*}
    \bigl| \mathbb{P}(L_{n+1}(\widehat{\lambda}_n) \in B) - (t\mu + (1-t)\nu)(B) \bigr| \leq \mathbb{P}(\widehat{\lambda}_n \neq 1) \to 0 \,.
  \end{equation*}
  Thus $\mathrm{Law}(L_{n+1}(\widehat{\lambda}_n))$ converges to $t\mu + (1-t)\nu$ in total variation and in particular weakly, and weak continuity of $\mathcal{R}$ completes the proof.
\end{proof}

\begin{proof}[Proof of \cref{thm:main}]
  A weakly continuous risk functional is lower semicontinuous, so (ii) implies (i) by \cref{prop:sufficiency}. If (i) holds and $(L_i)_{i \geq 1}$ is exchangeable, then $L_1, \ldots, L_{n+1}$ is exchangeable for every $n$, and (i) gives $\mathcal{R}(\mathrm{Law}(L_{n+1}(\widehat{\lambda}_n))) \leq \alpha$ for every $n$, which implies (iii). Finally, suppose that $\mathcal{R}$ is not quasi-convex. Then there are $\mu, \nu \in \mathcal{P}(E)$ and $t \in [0,1]$ with $\mathcal{R}(t\mu + (1-t)\nu) > \max\{\mathcal{R}(\mu), \mathcal{R}(\nu)\}$, and necessarily $t \in (0,1)$. Any $\alpha$ strictly between these two values satisfies \eqref{eq:violation}, and \cref{prop:necessity} yields an admissible risk limit and an exchangeable sequence for which (iii) fails. Hence (iii) implies (ii).
\end{proof}

\begin{proof}[Proof of \cref{cor:nonconservative}]
  If $\mathcal{R}$ is quasi-convex, the direct calibration rule is valid by \cref{thm:main}. In the models of \eqref{eq:nonconservative} it selects $\lambda = 1$ eventually almost surely, by the argument of Step~1 in the proof of \cref{prop:necessity}, so it is asymptotically nonconservative. Conversely, let $\mathcal{R}$ be not quasi-convex and let $(h_{n,\alpha})$ be asymptotically nonconservative. There are $\mu, \nu \in \mathcal{P}(E)$, $t \in (0,1)$ and $\alpha$ with $\max\{\mathcal{R}(\mu), \mathcal{R}(\nu)\} < \alpha < \mathcal{R}(t\mu + (1-t)\nu)$, and $\alpha$ is admissible because $\mathcal{R}(\delta_0) \leq \mathcal{R}(\mu)$. Let $J$, $V_i$ and $L_i(\lambda) = \lambda V_i$ be as in the proof of \cref{prop:necessity}, and let $\widehat{\lambda}_n := h_{n,\alpha}(L_1, \ldots, L_n)$. Conditionally on $J = 1$ and on $J = 0$, the $V_i$ are i.i.d.\ with law $\mu$ and $\nu$, both of risk below $\alpha$, so $\widehat{\lambda}_n \to 1$ in probability. Since $|L_{n+1}(\widehat{\lambda}_n) - V_{n+1}| = (1 - \widehat{\lambda}_n) V_{n+1} \leq 1 - \widehat{\lambda}_n$ and every $V_{n+1}$ has law $t\mu + (1-t)\nu$, the law of $L_{n+1}(\widehat{\lambda}_n)$ converges weakly to $t\mu + (1-t)\nu$ \citep[Theorem~2.7]{vandervaart1998}. Weak continuity gives $\mathcal{R}(\mathrm{Law}(L_{n+1}(\widehat{\lambda}_n))) \to \mathcal{R}(t\mu + (1-t)\nu) > \alpha$, so the family is not valid at $\alpha$ for large $n$.
\end{proof}

\section{Proofs for \cref{sec:discussion}}
\label[appendix]{sec:proofs-discussion}
This appendix contains the verifications for \cref{sec:discussion}, the proofs of \cref{prop:expectiles,cor:distortion,prop:iid}, a corollary on single risk limits, a corollary on prediction sets and three further examples.

\paragraph{Mean and value-at-risk.}
The mean is affine in $\mu$ and weakly continuous. For the value-at-risk and $c \in [0,1)$, right-continuity of $F_\mu$ gives $\mathrm{VaR}_\beta(\mu) \leq c$ if and only if $F_\mu(c) \geq \beta$. Hence
\begin{equation*}
  A_c = \{\mu \in \mathcal{P}(E) \mid \mu([0,c]) \geq \beta\} \qquad \text{for } c \in [0,1) \,,
\end{equation*}
while $A_c = \mathcal{P}(E)$ for $c \geq 1$ and $A_c = \emptyset$ for $c < 0$. These sets are convex, and they are closed because $\mu \mapsto \mu([0,c])$ is upper semicontinuous by the portmanteau theorem \citep[Lemma~2.2]{vandervaart1998}. The value-at-risk is not weakly continuous: for $k \geq 1/\beta$ the measures $(\beta - \frac{1}{k})\delta_0 + (1 - \beta + \frac{1}{k})\delta_1$ have value-at-risk $1$ and converge to $\beta\delta_0 + (1-\beta)\delta_1$, whose value-at-risk is $0$.

\paragraph{Shortfall risks.}
For fixed $\mu$, the map $m \mapsto \int v(x - m) \,\mu(\mathrm{d}x)$ is continuous and strictly decreasing, positive for $m < 0$ and nonpositive for $m \geq 1$. Hence $\mathcal{R}_v(\mu) \in [0,1]$, and for every $c \in \mathbb{R}$
\begin{equation*}
  A_c = \Bigl\{\mu \in \mathcal{P}(E) \Bigm| \int v(x - c) \,\mu(\mathrm{d}x) \leq 0 \Bigr\} \,.
\end{equation*}
Each sublevel set is defined by one linear inequality with a continuous integrand, so it is closed and convex, and $\mathcal{R}_v$ is monotone because $v$ is increasing. It is weakly continuous, since $\int v(x - m) \,\mu(\mathrm{d}x)$ is weakly continuous in $\mu$ and strictly decreasing in $m$. Expectiles show that quasi-convexity is strictly weaker than convexity on $\mathcal{P}(E)$: for $\tau > 1/2$ the $\tau$-expectile of $\frac{1}{2}(\delta_0 + \delta_1)$ is $\tau$, which exceeds the average $\frac{1}{2}$ of the expectiles of $\delta_0$ and $\delta_1$. A bound on the $\tau$-expectile also bounds the probability of large losses. If the $\tau$-expectile of $\mu$ is at most $\alpha$ and $0 \leq \alpha < u \leq 1$, then
\begin{equation*}
  \mu([u, 1]) \leq \frac{(1-\tau)\alpha}{\tau(u - \alpha) + (1-\tau)\alpha} \,,
\end{equation*}
with equality for a law on $\{0, u\}$. Indeed, with $p := \mu([u,1])$, the definition of the expectile gives the middle inequality in
\begin{equation*}
  \tau (u - \alpha) p \leq \tau \int (x - \alpha)_+ \,\mu(\mathrm{d}x) \leq (1-\tau) \int (\alpha - x)_+ \,\mu(\mathrm{d}x) \leq (1-\tau) \alpha (1 - p) \,.
\end{equation*}
For $\tau = 0.9$ and $\alpha = 0.2$, the probability of a loss of at least $\frac12$ is at most $0.069$, while a mean of at most $0.2$ allows $0.4$.

\paragraph{Worst-case loss.}
The risk functional $\mathcal{R}_\rho(\mu) = \max \operatorname{supp} \mu$ of the worst-case loss has the convex and closed sublevel sets $A_c = \{\mu \mid \mu((c,1]) = 0\}$, but it is not weakly continuous: $(1 - \frac{1}{k})\delta_0 + \frac{1}{k}\delta_1 \to \delta_0$, while the risk stays $1$. By \cref{prop:sufficiency} it admits direct calibration, but only trivially, since every padded empirical measure has risk $1$ and the rule therefore selects $\widehat{\lambda} = 0$ at every risk limit below $1$. This is the endpoint of the growing sample sizes that the expectiles need as $\tau \to 1$.

\paragraph{Distortion risk measures.}
The survival function $S_\mu(x) := \mu((x,1])$ satisfies $S_{t\mu + (1-t)\nu} = tS_\mu + (1-t)S_\nu$, so a convex $g$ makes $\mathcal{R}_g$ convex on $\mathcal{P}(E)$ and in particular quasi-convex. A convex $g$ also satisfies $g(p) \leq p$, so $\mathcal{R}_g$ never exceeds the mean. For continuous $g$, the functional $\mathcal{R}_g$ is monotone and weakly continuous: if $\mu_k \to \mu$, then $S_{\mu_k}(x) \to S_\mu(x)$ at every continuity point $x$ of $F_\mu$, hence for all but countably many $x$, and dominated convergence applies in \eqref{eq:examples}.

\begin{proof}[Proof of \cref{prop:expectiles}]
  Throughout, $X$ and $Y$ denote bounded random variables on the atomless probability space on which $\rho$ is defined. By law invariance, $\mathcal{R}(\mathrm{Law}(X)) := \rho(X)$ extends $\mathcal{R}_\rho$ to all laws on $\mathbb{R}$ with bounded support. For $a \in \mathbb{R}$ and $s > 0$, translation invariance and positive homogeneity give $\mathcal{R}(\mathrm{Law}(a + sX)) = a + s\,\mathcal{R}(\mathrm{Law}(X))$, and the image of laws under $x \mapsto a + sx$ commutes with mixtures. Since any two laws with bounded support are mapped into $\mathcal{P}(E)$ by such a map, $\mathcal{R}$ is quasi-convex on all laws with bounded support whenever $\mathcal{R}_\rho$ is quasi-convex.

  \emph{The two cases are quasi-convex.} The expectile $e_\tau$ is coherent for $\tau \geq 1/2$ \citep[Proposition~6]{bellini2014}, and it induces a shortfall risk, so its sublevel sets are convex by the paragraph on shortfall risks above. The worst-case loss was treated above.

  \emph{Two standard facts.} (a) For every event $A$ and $\mathcal{G} := \sigma(A)$, $\rho(\mathbb{E}[X \mid \mathcal{G}]) \leq \rho(X)$; in particular $\rho(X) \geq \mathbb{E}[X]$. Indeed, if $U$ is uniform on $(0,1)$, then $\tilde{\rho}(Y) := \rho(Y(U))$ is a law-invariant coherent risk measure on the standard probability space $(0,1)$ with $\rho(X) = \tilde{\rho}(q)$ for the quantile function $q$ of $X$, so $\tilde{\rho}$ has the Fatou property \citep{jouini2006}, and Kusuoka's representation \citep{kusuoka2001} writes $\rho$ as a supremum of mixtures $\int \mathrm{CVaR}_\beta \, m(\mathrm{d}\beta)$ over a set of probability measures $m$ on $[0,1)$, with $\mathrm{CVaR}_0$ the mean. Each $\mathrm{CVaR}_\beta(X)$ is the supremum of $\mathbb{E}[ZX]$ over $0 \leq Z \leq 1/(1-\beta)$ with $\mathbb{E}[Z] = 1$ \citep[Chapter~4]{foellmerschied2016}, and $\mathbb{E}[Z\,\mathbb{E}[X \mid \mathcal{G}]] = \mathbb{E}[\mathbb{E}[Z \mid \mathcal{G}]\,X]$, where $\mathbb{E}[Z \mid \mathcal{G}]$ satisfies the same constraints; see also \citet{bauerlemuller2006}. (b) Monotonicity and translation invariance make $\rho$ and $e_\tau$ $1$-Lipschitz with respect to the supremum norm.

  \emph{Notation.} Let $h(p) := \rho(\mathbf{1}_A)$ for an event $A$ with $\mathbb{P}(A) = p \in [0,1]$; such events exist since the space is atomless, and $h$ is well defined by law invariance. Then $h$ is nondecreasing, $h(0) = 0$, $h(1) = 1$ and $h(p) \geq p$ by (a). For $x < y$, the variable $x + (y - x)\mathbf{1}_A$ gives
  \begin{equation}
    \label{eq:two-point}
    \mathcal{R}\bigl((1-p)\delta_x + p\,\delta_y\bigr) = x + (y - x)\,h(p) \,.
  \end{equation}
  For the $\tau$-expectile the same identity holds with $h_\omega(p) := \omega p/(\omega p + 1 - p)$ and $\omega := \tau/(1-\tau)$ in place of $h$. Assume from now on that $\mathcal{R}_\rho$ is quasi-convex.

  \emph{Step 1: $\kappa_1(p) := p/h(p)$ is concave on $(0,1]$.} Let $p_1, p_2 \in (0,1]$, $t \in (0,1)$ and $\bar{p} := tp_1 + (1-t)p_2$. Put $y_i := 1/h(p_i) - 1 \geq 0$ and $\mu_i := (1-p_i)\delta_{-1} + p_i\delta_{y_i}$, so that $\mathcal{R}(\mu_i) = 0$ by \eqref{eq:two-point}. Let $X$ have law $t\mu_1 + (1-t)\mu_2$, so that $\mathcal{R}(\mathrm{Law}(X)) \leq 0$, and let $A := \{X \neq -1\}$. Then $\mathbb{P}(A) = \bar{p}$ and $\mathbb{E}[X \mid \sigma(A)] = -\mathbf{1}_{A^c} + \bar{y}\,\mathbf{1}_A$ with $\bar{p}(\bar{y} + 1) = t\kappa_1(p_1) + (1-t)\kappa_1(p_2)$. By (a) and \eqref{eq:two-point}, $-1 + (\bar{y} + 1)h(\bar{p}) \leq \rho(X) \leq 0$, that is, $t\kappa_1(p_1) + (1-t)\kappa_1(p_2) = \bar{p}(\bar{y} + 1) \leq \kappa_1(\bar{p})$.

  \emph{Step 2: $\kappa_2(p) := (1-p)/(1-h(p))$ is convex on $J := \{p \in [0,1) \mid h(p) < 1\}$.} The set $J$ is an interval containing $0$. Let $p_1, p_2 \in J$, $t \in (0,1)$ and $\bar{p} := tp_1 + (1-t)p_2$. Put $z_i := 1/(1 - h(p_i))$ and $\nu_i := (1-p_i)\delta_{-z_i} + p_i\delta_0$, so that $\mathcal{R}(\nu_i) = -1$. Let $Y$ have law $t\nu_1 + (1-t)\nu_2$, so that $\rho(Y) \leq -1$, and let $A := \{Y = 0\}$. Then $\mathbb{E}[Y \mid \sigma(A)] = -\bar{z}\,\mathbf{1}_{A^c}$ with $(1-\bar{p})\bar{z} = t\kappa_2(p_1) + (1-t)\kappa_2(p_2)$. By (a) and \eqref{eq:two-point}, $-\bar{z}(1 - h(\bar{p})) \leq -1$. Hence $h(\bar{p}) < 1$, so $\bar{p} \in J$, and $\kappa_2(\bar{p}) \leq (1-\bar{p})\bar{z} = t\kappa_2(p_1) + (1-t)\kappa_2(p_2)$.

  \emph{Step 3: either $h = 1$ on $(0,1]$, or $h = h_\omega$ for some $\omega \geq 1$.} For $p \in J \setminus \{0\}$ let $r(p) := h(p)(1-p)/\bigl((1-h(p))\,p\bigr)$, which is at least $1$ because $h(p) \geq p$. The function $w_1(p) := \kappa_1(p) - p$ is concave on $(0,1]$ with $w_1(1) = 0$, so $w_1(p)/(1-p)$ is nondecreasing on $(0,1)$; on $J \setminus \{0\}$ it equals $1/r(p)$. The function $w_2(p) := \kappa_2(p) - (1-p)$ is convex on $J$ with $w_2(0) = 0$, so $w_2(p)/p$ is nondecreasing on $J \setminus \{0\}$, where it equals $r(p)$. Hence $r$ equals a constant $\omega \geq 1$ on $J \setminus \{0\}$, that is, $h = h_\omega$ on $J$. If $J = \{0\}$, then $h = 1$ on $(0,1]$. Otherwise let $p^* := \sup J > 0$. If $p^* < 1$, then $\kappa_1(p) = p + (1-p)/\omega$ for $p \in J \setminus \{0\}$ and $\kappa_1(p) = p$ for $p \in (p^*,1]$, so $\kappa_1$ jumps at $p^*$, which contradicts the continuity of the concave function $\kappa_1$ on $(0,1)$. Hence $J = [0,1)$ and $h = h_\omega$ on $[0,1]$.

  \emph{Step 4: if $h = 1$ on $(0,1]$, then $\rho$ is the worst-case loss.} Let $\varepsilon > 0$ and $A := \{X > \operatorname{ess\,sup} X - \varepsilon\}$, so that $\mathbb{P}(A) > 0$. The variable $\mathbb{E}[X \mid \sigma(A)]$ takes the value $\mathbb{E}[X \mid A]$ on $A$ and a smaller value on $A^c$, so \eqref{eq:two-point} and (a) give $\operatorname{ess\,sup} X - \varepsilon \leq \mathbb{E}[X \mid A] = \rho(\mathbb{E}[X \mid \sigma(A)]) \leq \rho(X)$. Monotonicity gives $\rho(X) \leq \operatorname{ess\,sup} X$.

  \emph{Step 5: if $h = h_\omega$, then $\rho \geq e_\tau$ with $\tau := \omega/(1+\omega) \in [1/2,1)$.} By \eqref{eq:two-point}, $\rho$ and $e_\tau$ agree on variables with at most two values. Let $X$ be bounded; by translation invariance we may assume $e_\tau(X) = 0$ and $X \neq 0$, so that $\tau\,\mathbb{E}[X_+] = (1-\tau)\,\mathbb{E}[X_-] > 0$. For $A := \{X > 0\}$ the variable $\bar{X} := \mathbb{E}[X \mid \sigma(A)]$ is positive on $A$ and nonpositive on $A^c$, so $\mathbb{E}[\bar{X}_\pm] = \mathbb{E}[X_\pm]$ and $e_\tau(\bar{X}) = 0$. Since $\bar{X}$ has two values, $\rho(\bar{X}) = 0$, and (a) gives $\rho(X) \geq 0$.

  \emph{Step 6: if $h = h_\omega$, then $\rho \leq e_\tau$.} Let $f(x) := \tau x_+ - (1-\tau)x_-$, so that a law $\mu$ with bounded support has $e_\tau$-risk $0$ if and only if $\int f \,\mathrm{d}\mu = 0$. We show by strong induction on the number $k$ of atoms that every finitely supported $\mu$ with $\int f \,\mathrm{d}\mu = 0$ has $\mathcal{R}(\mu) \leq 0$. For $k = 1$, $\mu = \delta_0$, and for $k = 2$, \eqref{eq:two-point} gives $\mathcal{R}(\mu) = 0$. For $k \geq 3$, $\mu$ has atoms $x_- < 0 < x_+$ because $f$ has the sign of its argument. Let $\pi := (1-q)\delta_{x_-} + q\,\delta_{x_+}$ with $q \in (0,1)$ such that $\int f \,\mathrm{d}\pi = 0$, and let $s \in (0,1)$ be the largest number with $s\pi \leq \mu$. Then $\mu' := (\mu - s\pi)/(1-s)$ is a probability measure with at most $k - 1$ atoms and $\int f \,\mathrm{d}\mu' = 0$, and quasi-convexity gives $\mathcal{R}(\mu) \leq \max\{\mathcal{R}(\pi), \mathcal{R}(\mu')\} \leq 0$. By translation invariance, $\rho(X) \leq e_\tau(X)$ for every simple $X$, and by (b) for every bounded $X$. Together with Step 5, $\rho = e_\tau$.

  \emph{The second assertion.} The worst-case loss is not weakly continuous. The risk functional $\mathcal{R}_\rho$ is monotone (\cref{sec:measurability}). If it is weakly continuous, then by \cref{thm:main} it admits direct calibration if and only if it is quasi-convex, that is, by the first assertion, if and only if $\rho$ is the $\tau$-expectile for some $\tau \in [1/2,1)$.
\end{proof}

Convex sublevel sets would give convex level sets if $\mathcal{R}_\rho$ were also quasi-concave on distributions, but this fails in general. For the law-invariant coherent risk measure $\rho(X) := \max\{\mathrm{CVaR}_{1/2}(X), \frac12\mathbb{E}[X] + \frac12\mathrm{CVaR}_{3/4}(X)\}$, the laws $\mu := \frac34\delta_0 + \frac14\delta_1$ and $\nu := \frac12\delta_0 + \frac38\delta_{1/2} + \frac18\delta_1$ both have risk $\frac58$, while their equal mixture has risk $\frac{37}{64}$.

\begin{proof}[Proof of \cref{cor:distortion}]
  By the paragraph on distortion risk measures above, $\mathcal{R}_g$ is monotone and weakly continuous, and it is quasi-convex if $g$ is convex. \Cref{thm:main} therefore reduces the first assertion to the statement that quasi-convexity of $\mathcal{R}_g$ forces $g$ to be convex. \citet[Theorem~1]{wangwu2025} show that $\mathcal{R}_g$ is quasi-convex on $\mathcal{P}(E)$ if and only if $g$ is convex or $\mathcal{R}_g$ belongs to a specific family of quantile-type functionals, called min-quantile mixtures there, whose distortion functions are step functions and hence discontinuous. Their theorem holds on every convex set of compactly supported laws that contains three point masses, such as $\mathcal{P}(E)$, and their functional $I_h$, which applies $h$ to the survival function as \eqref{eq:examples} does, is $\mathcal{R}_g$ for $h = g$. For concave $g$ we give a direct argument. A concave distortion function that is also convex is affine and hence the identity, so it suffices to show that $\mathcal{R}_g$ is not quasi-convex if $g$ is concave and $g \neq \mathrm{id}$. In that case $\psi(p) := g(p) - p$ is concave and nonnegative, and $\psi(p) > 0$ for all $p \in (0,1)$, since a zero of $\psi$ in $(0,1)$ would force $\psi = 0$ by concavity. Since $g$ is differentiable outside a countable set and $g(p) < 1$ for small $p$ by continuity at $0$, we can choose $p \in (0,1)$ with $g(p) < 1$ at which $g$ is differentiable. Concavity gives $g'(p) \geq (1 - g(p))/(1-p) > 0$. Let $a := g(p)$, $\mu := \delta_a$ and $\nu := (1-p)\delta_0 + p\delta_1$, so that $\mathcal{R}_g(\mu) = \mathcal{R}_g(\nu) = g(p)$. For $r \in [0,1)$ the survival function of $r\mu + (1-r)\nu$ equals $r + (1-r)p$ on $[0,a)$ and $(1-r)p$ on $[a,1)$, so
  \begin{equation*}
    \varphi(r) := \mathcal{R}_g(r\mu + (1-r)\nu) = a\, g(r + (1-r)p) + (1-a)\, g((1-r)p) \,.
  \end{equation*}
  We have $\varphi(0) = g(p)$, and the right derivative of $\varphi$ at $0$ is $g'(p)\,(a(1-p) - (1-a)p) = g'(p)\, \psi(p) > 0$. Hence $\varphi(r) > \max\{\mathcal{R}_g(\mu), \mathcal{R}_g(\nu)\}$ for small $r > 0$.
\end{proof}

\begin{corollary}
  \label[corollary]{cor:every-limit}
  Let $\mathcal{R}$ be $\mathcal{R}_\rho$ for a law-invariant coherent risk measure $\rho$ with $\rho \neq e_\tau$ for all $\tau \in [1/2,1)$ such that $\mathcal{R}_\rho$ is weakly continuous, or $\mathcal{R}_g$ for a continuous distortion function $g$ that is not convex. Then for every $\alpha \in (0,1)$ there is an exchangeable sequence $(L_i)_{i \geq 1}$ of random elements of $\mathcal{L}$ for which the direct calibration rule at the risk limit $\alpha$ satisfies
  \begin{equation*}
    \lim_{n \to \infty} \mathcal{R}\bigl(\mathrm{Law}(L_{n+1}(\widehat{\lambda}_n))\bigr) > \alpha \,.
  \end{equation*}
\end{corollary}

\begin{proof}
  In both cases $\mathcal{R}$ is monotone and weakly continuous, and it is not quasi-convex: for $\mathcal{R}_\rho$ by \cref{prop:expectiles}, since the worst-case loss is not weakly continuous, and for $\mathcal{R}_g$ by \cref{cor:distortion,thm:main}. Hence there are $\mu, \nu \in \mathcal{P}(E)$, $t \in (0,1)$ and $c \in \mathbb{R}$ with $\max\{\mathcal{R}(\mu), \mathcal{R}(\nu)\} < c < \mathcal{R}(t\mu + (1-t)\nu)$, and $c \in (0,1)$ because $\mathcal{R}$ takes values in $[0,1]$. For $a \geq 0$ and $s > 0$ with $a + s \leq 1$, write $\mu^{a,s}$ for the image of $\mu$ under $x \mapsto a + sx$. Translation invariance and positive homogeneity give $\mathcal{R}_\rho(\mu^{a,s}) = a + s\,\mathcal{R}_\rho(\mu)$, and substituting $x = a + sy$ in \eqref{eq:examples} gives $\mathcal{R}_g(\mu^{a,s}) = a + s\,\mathcal{R}_g(\mu)$, since $g(1) = 1$ and $g(0) = 0$. Choose $s > 0$ with $s \leq \alpha/c$ and $s \leq (1-\alpha)/(1-c)$, and let $a := \alpha - sc$, so that $a \geq 0$ and $a + s \leq 1$. Since images commute with mixtures,
  \begin{equation*}
    \max\{\mathcal{R}(\mu^{a,s}), \mathcal{R}(\nu^{a,s})\} < a + sc = \alpha < \mathcal{R}\bigl(t\mu^{a,s} + (1-t)\nu^{a,s}\bigr) \,,
  \end{equation*}
  and \cref{prop:necessity} gives the claim.
\end{proof}

\begin{corollary}
  \label[corollary]{cor:prediction-sets}
  Let $\mathcal{R}$ be monotone and weakly continuous. The direct calibration rule is valid at every admissible risk limit for every $n$ and every exchangeable sequence of observations $Z_1, \ldots, Z_{n+1}$ in the setting of \cref{ex:prediction-sets}, with $L_i := \ell_{Z_i}$, if and only if $\mathcal{R}$ is quasi-convex. If $\mathcal{R} = \mathcal{R}_g$ for a continuous distortion function $g$ that is not convex, there are a risk limit $\alpha$ and an exchangeable sequence of observations with two relevant labels each for which
  \begin{equation*}
    \lim_{n \to \infty} \mathcal{R}_g\bigl(\mathrm{Law}(L_{n+1}(\widehat{\lambda}_n))\bigr) > \alpha \,.
  \end{equation*}
\end{corollary}

\begin{proof}
  Every $\ell_z$ belongs to $\mathcal{L}$, so the rule is valid by \cref{prop:sufficiency} if $\mathcal{R}$ is quasi-convex. Otherwise there are $\mu, \nu \in \mathcal{P}(E)$, $t \in (0,1)$ and $\alpha$ with $\max\{\mathcal{R}(\mu), \mathcal{R}(\nu)\} < \alpha < \mathcal{R}(t\mu + (1-t)\nu)$. For an integer $m \geq 1$, let $\mu_m$ and $\nu_m$ be the images of $\mu$ and $\nu$ under $x \mapsto \lceil mx \rceil / m$. They converge weakly to $\mu$ and $\nu$ as $m \to \infty$, so by weak continuity the same inequalities hold for $\mu_m$ and $\nu_m$ when $m$ is large, and we fix such an $m$. Let $\mathcal{Y} := \{1, \ldots, m\}$ and $\mathcal{X} := \{0, 1, \ldots, m\}$, let all labels of every case be relevant, and for some $c \in (0,1)$ let $s(x, y) := c$ if $y \leq x$ and $s(x, y) := 1$ otherwise. A case with feature $x$ then has the loss $\ell(\lambda) = \frac{x}{m} \mathbf{1}_{\{\lambda > c\}}$, which equals $x/m$ at $\lambda = 1$. Take the features $X_i := m V_i$, with $V_i$ constructed from $\mu_m$ and $\nu_m$ as in the proof of \cref{prop:necessity}. That proof uses the loss functions only through their values $V_i$ at $\lambda = 1$, so it applies unchanged and gives the limit $\mathcal{R}(t\mu_m + (1-t)\nu_m) > \alpha$.

  For $\mathcal{R}_g$ with $g$ continuous and not convex, the theorem of \citet{wangwu2025} used in the proof of \cref{cor:distortion} also holds on $\mathcal{P}(\{0, \frac12, 1\})$, which is convex and contains three point masses. Its exceptions have discontinuous distortion functions, and on $\mathcal{P}(\{0, \frac12, 1\})$ the values $\mathcal{R}_g((1-p)\delta_0 + p\delta_1) = g(p)$ still determine $g$. Hence $\mathcal{R}_g$ is not quasi-convex on $\mathcal{P}(\{0, \frac12, 1\})$, so $\mu$ and $\nu$ can be taken there, and $m = 2$ needs no rounding.
\end{proof}

\begin{proof}[Proof of \cref{prop:iid}]
  Write $\nu_\lambda := \mathrm{Law}(L_1(\lambda))$ for $\lambda \in E$. By the same arguments as for the padded empirical measure, $\lambda \mapsto \nu_\lambda$ is nondecreasing with respect to $\leq_{\mathrm{st}}$ and weakly left-continuous, and $\nu_0 = \delta_0$. Fix $\eta > 0$ and let $b := \sup\{\lambda \in E \mid \mathcal{R}(\nu_\lambda) \leq \alpha + \eta\}$. As in Step~1 of the proof of \cref{prop:sufficiency}, $\mathcal{R}(\nu_b) \leq \alpha + \eta$.

  We first show that $\mathbb{P}(\widehat{\lambda}_n > b) \to 0$. This is trivial if $b = 1$. If $b < 1$, let $L_i(b+) := \lim_{\lambda \downarrow b} L_i(\lambda)$ be the right limits at $b$. They are i.i.d., and their law is the weak limit of $\nu_\lambda$ as $\lambda \downarrow b$, so weak continuity gives $\mathcal{R}(\mathrm{Law}(L_1(b+))) \geq \alpha + \eta$. As in Step~1 of the proof of \cref{prop:necessity}, the padded empirical measure $\xi_n := \frac{1}{n+1}(\sum_{i=1}^n \delta_{L_i(b+)} + \delta_1)$ converges weakly to $\mathrm{Law}(L_1(b+))$ almost surely, so almost surely $\mathcal{R}(\xi_n) > \alpha$ for all sufficiently large $n$. On the event $\{\widehat{\lambda}_n > b\}$ there is a $\lambda > b$ with $\mathcal{R}(\widehat{\mu}_\lambda) \leq \alpha$, and since $L_i(b+) \leq L_i(\lambda)$ we get $\xi_n \leq_{\mathrm{st}} \widehat{\mu}_\lambda$ and $\mathcal{R}(\xi_n) \leq \alpha$. Hence $\mathbb{P}(\widehat{\lambda}_n > b) \leq \mathbb{P}(\mathcal{R}(\xi_n) \leq \alpha) \to 0$.

  Now let $\overline{L}_{n+1} := L_{n+1}(b)$ on $\{\widehat{\lambda}_n \leq b\}$ and $\overline{L}_{n+1} := 1$ otherwise. Then $L_{n+1}(\widehat{\lambda}_n) \leq \overline{L}_{n+1}$, and $\mathrm{Law}(\overline{L}_{n+1})$ differs from $\mathrm{Law}(L_{n+1}(b)) = \nu_b$ by at most $\mathbb{P}(\widehat{\lambda}_n > b)$ in total variation. Monotonicity and weak continuity give
  \begin{equation*}
    \limsup_{n \to \infty} \mathcal{R}\bigl(\mathrm{Law}(L_{n+1}(\widehat{\lambda}_n))\bigr) \leq \lim_{n \to \infty} \mathcal{R}(\mathrm{Law}(\overline{L}_{n+1})) = \mathcal{R}(\nu_b) \leq \alpha + \eta \,,
  \end{equation*}
  and $\eta > 0$ was arbitrary. The first part of the proof shows that almost surely $\widehat{\lambda}_n \leq b$ for all sufficiently large $n$. Since $L_{n+1}$ is independent of $L_1, \ldots, L_n$, the conditional law of $L_{n+1}(\widehat{\lambda}_n)$ given $L_1, \ldots, L_n$ is $\nu_{\widehat{\lambda}_n}$, and since $\nu_\lambda$ is nondecreasing in $\lambda$, almost surely $\mathcal{R}(\nu_{\widehat{\lambda}_n}) \leq \mathcal{R}(\nu_b) \leq \alpha + \eta$ for all sufficiently large $n$. Taking $\eta = 1/k$ for all $k \in \mathbb{N}$ gives the conditional statement.
\end{proof}

\paragraph{Examples.}
\begin{example}[Conditional value-at-risk with i.i.d.\ data]
  \label[example]{ex:cvar-iid}
  Let $V_1, V_2, \ldots$ be i.i.d.\ Bernoulli random variables with $\mathbb{P}(V_i = 1) = 1/2$, let $L_i(\lambda) := \lambda V_i$, and consider $\mathrm{CVaR}_{1/2}$, $\alpha = 1/2$ and $n = 99$. Let $K := \sum_{i=1}^{99} V_i$. For $\lambda \in [0,1]$ the padded empirical measure has mass $1/100$ at $1$, mass $K/100$ at $\lambda$ and mass $(99-K)/100$ at $0$, and \eqref{eq:examples} with $g(p) = \min\{2p, 1\}$ gives
  \begin{equation*}
    \mathrm{CVaR}_{1/2}(\widehat{\mu}_\lambda) = \frac{1 + \lambda \min\{K, 49\}}{50} \,.
  \end{equation*}
  The direct calibration rule therefore selects $\widehat{\lambda}_{99} = 24/\max\{24, \min\{K, 49\}\}$. Since $V_{100}$ is independent of $K$, the selected loss $\widehat{\lambda}_{99} V_{100}$ has survival function $x \mapsto \frac{1}{2}\mathbb{P}(\widehat{\lambda}_{99} > x)$, which takes values in $[0, \frac12]$, so \eqref{eq:examples} gives
  \begin{align*}
    &\mathrm{CVaR}_{1/2}\bigl(\mathrm{Law}(L_{100}(\widehat{\lambda}_{99}))\bigr) = \mathbb{E}[\widehat{\lambda}_{99}] \\
    &\quad= \frac{1}{2^{99}} \sum_{k=0}^{99} \binom{99}{k} \frac{24}{\max\{24, \min\{k, 49\}\}} \\
    &\quad= 0.50974\ldots > \frac{1}{2} \,.
  \end{align*}
\end{example}

\begin{example}[Validity at a single risk limit]
  \label[example]{ex:single-level}
  Let $\mathcal{R}(\mu) := \min\{\mathrm{mean}(\mu), \frac14 + \int (x - \frac12)_+ \,\mu(\mathrm{d}x)\}$, where $u_+ := \max\{u, 0\}$. This risk functional is monotone and weakly continuous, and $\mathcal{R}(\delta_0) = 0$. The atom at $1$ gives $\int (x - \frac12)_+ \,\widehat{\mu}_\lambda(\mathrm{d}x) \geq \frac{1}{2(n+1)} > 0$, so at the risk limit $\alpha = \frac14$ the constraint $\mathcal{R}(\widehat{\mu}_\lambda) \leq \frac14$ is equivalent to $\mathrm{mean}(\widehat{\mu}_\lambda) \leq \frac14$. The direct calibration rule at the risk limit $\frac14$ therefore coincides with CRC, and the selected loss satisfies $\mathcal{R}(\mathrm{Law}(L_{n+1}(\widehat{\lambda}))) \leq \mathrm{mean}(\mathrm{Law}(L_{n+1}(\widehat{\lambda}))) \leq \frac14$ by \cref{prop:sufficiency} for the mean. Nevertheless $\mathcal{R}$ is not quasi-convex: $\delta_{1/2}$ and $\frac34\delta_0 + \frac14\delta_1$ both have risk $1/4$, while their equal mixture has mean $3/8$ and risk $5/16$.
\end{example}

\begin{example}[Lower semicontinuity is not enough]
  \label[example]{ex:continuity}
  Let $\mathcal{R}(\mu) := \frac12 \mathrm{mean}(\mu) + \frac12 \max \operatorname{supp} \mu$, the risk functional of the coherent risk measure $\rho(X) = \frac12 \mathbb{E}[X] + \frac12 \operatorname{ess\,sup} X$. It is monotone and lower semicontinuous, and it is not quasi-convex: $\delta_{3/4}$ and $\frac12\delta_0 + \frac12\delta_1$ have risk $\frac34$, while their equal mixture has risk $\frac{13}{16}$. Every padded empirical measure has an atom at $1$, so it has risk $\frac12 + \frac12 \mathrm{mean}(\widehat{\mu}_\lambda)$, and the direct calibration rule at a risk limit $\alpha \geq \frac12$ is CRC at the risk limit $2\alpha - 1$. Its selected loss has mean at most $2\alpha - 1$ and values in $[0,1]$, hence risk at most $\alpha$. For $\alpha < \frac12$ the rule selects $\widehat{\lambda} = 0$, where the loss is $0$. Hence $\mathcal{R}$ admits direct calibration without being quasi-convex, and $\rho$ is neither an expectile nor the worst-case loss, so \cref{prop:expectiles} also needs weak continuity for its second assertion.
\end{example}

\section{Details of the setup}
\label[appendix]{sec:measurability}
\paragraph{Conventions.}
Every topological space carries its Borel $\sigma$-field. The weak topology on $\mathcal{P}(E)$ is the coarsest topology for which $\mu \mapsto \int f \,\mathrm{d}\mu$ is continuous for every continuous $f \colon E \to \mathbb{R}$. Since $E$ is a compact metric space, this topology is metrizable, so closed sets and continuity can be described by sequences: $\mathcal{R}$ is lower semicontinuous if $\mathcal{R}(\mu) \leq \liminf_{k} \mathcal{R}(\mu_k)$ whenever $\mu_k \to \mu$, equivalently if all its sublevel sets are closed, and weakly continuous if $\mathcal{R}(\mu_k) \to \mathcal{R}(\mu)$ whenever $\mu_k \to \mu$. For a random variable $X$ on a probability space $(\Omega, \mathcal{A}, \mathbb{P})$ we write $\mathrm{Law}(X) := \mathbb{P} \circ X^{-1}$. If $X \leq Y$, then $\mathrm{Law}(X) \leq_{\mathrm{st}} \mathrm{Law}(Y)$.

\paragraph{Risk measures.}
In the sign convention for losses, $\rho$ is monetary if $\rho(X) \leq \rho(Y)$ whenever $X \leq Y$ and $\rho(X + m) = \rho(X) + m$ for $m \in \mathbb{R}$, and coherent if, in addition, $\rho(X + Y) \leq \rho(X) + \rho(Y)$ and $\rho(sX) = s\rho(X)$ for $s \geq 0$. The risk functional $\mathcal{R}_\rho$ is well defined and unique, since every $\mu \in \mathcal{P}(E)$ is the law of some $X$ on an atomless probability space, and law invariance means that $\mathrm{Law}(X) = \mathrm{Law}(Y)$ implies $\rho(X) = \rho(Y)$. It is monotone: if $\mu \leq_{\mathrm{st}} \nu$ and $U$ is uniformly distributed on $(0,1)$, then the quantile transforms $X := q_\mu(U)$ and $Y := q_\nu(U)$, with $q_\mu(u) := \inf\{x \in E \mid F_\mu(x) \geq u\}$, have laws $\mu$ and $\nu$ and satisfy $X \leq Y$. We call $\rho$ weakly continuous if $\mathcal{R}_\rho$ is. As a risk measure, the $\tau$-expectile $e_\tau(X)$ of a bounded random variable $X$ is the unique $m \in \mathbb{R}$ with $\tau\,\mathbb{E}[(X - m)_+] = (1-\tau)\,\mathbb{E}[(X - m)_-]$; it induces $\mathcal{R}_v$ with $v(u) = \tau u_+ - (1-\tau) u_-$.

\paragraph{Loss functions.}
Left-continuity of the loss functions ensures, together with lower semicontinuity of $\mathcal{R}$, that the supremum in \eqref{eq:direct-rule} is attained whenever the set is nonempty. CRC uses right-continuous losses that decrease in $\lambda$, which is the same convention after reflecting $\lambda$, and for the mean \eqref{eq:direct-rule} is the rule of CRC in the form of \citet[Proposition~1]{yeh2025}. We equip $\mathcal{L}$ with the $\sigma$-field generated by the evaluation maps $\ell \mapsto \ell(\lambda)$, $\lambda \in E$, and its finite powers $\mathcal{L}^m$ with the product $\sigma$-fields, so a random element $L$ of $\mathcal{L}$ is a random function whose values $L(\lambda)$ are random variables. Exchangeability of $L_1, \ldots, L_{n+1}$ means that $(L_{\pi(1)}, \ldots, L_{\pi(n+1)})$ has the same law on $\mathcal{L}^{n+1}$ as $(L_1, \ldots, L_{n+1})$ for every permutation $\pi$ of $\{1, \ldots, n+1\}$, and an infinite sequence $(L_i)_{i \geq 1}$ is exchangeable if $(L_1, \ldots, L_m)$ is exchangeable for every $m$. In applications the loss functions are computed from observations: if $Z_1, \ldots, Z_{n+1}$ are exchangeable random elements of a measurable space $\mathcal{Z}$ and $(z, \lambda) \mapsto \ell_z(\lambda)$ is a measurable map from $\mathcal{Z} \times E$ to $E$ with $\ell_z \in \mathcal{L}$ for every $z \in \mathcal{Z}$, then $L_i := \ell_{Z_i}$, $i = 1, \ldots, n+1$, are exchangeable random elements of $\mathcal{L}$.

\paragraph{Calibration rules.}
A \emph{calibration rule} is a measurable map $h \colon \mathcal{L}^n \to E$, and it is valid at the risk limit $\alpha$ if $\widehat{\lambda} := h(L_1, \ldots, L_n)$ satisfies $\mathcal{R}(\mathrm{Law}(L_{n+1}(\widehat{\lambda}))) \leq \alpha$. Since $L_{n+1}(\widehat{\lambda}) \geq 0$, monotonicity gives $\mathcal{R}(\mathrm{Law}(L_{n+1}(\widehat{\lambda}))) \geq \mathcal{R}(\delta_0)$ for every calibration rule, and the constant rule $\widehat{\lambda} = 0$ attains this value. Since every $L_i$ is nondecreasing, $\widehat{\mu}_\lambda$ increases in $\lambda$ with respect to $\leq_{\mathrm{st}}$, so for a monotone risk functional the set in \eqref{eq:direct-rule} is empty or an interval with left endpoint $0$. The following lemma shows that the direct calibration rule is a calibration rule when $\mathcal{R}$ is monotone and lower semicontinuous.

\begin{lemma}
  \label[lemma]{lem:measurability}
  \begin{enumerate}[label=(\alph*)]
    \item The map $\mathcal{L} \times E \to E$, $(\ell, \lambda) \mapsto \ell(\lambda)$, is measurable. In particular, $L_{n+1}(\widehat{\lambda})$ is a random variable for every calibration rule.
    \item If $\mathcal{R}$ is monotone and lower semicontinuous, then \eqref{eq:direct-rule} defines a calibration rule.
  \end{enumerate}
\end{lemma}

\begin{proof}
  For (a), let $Q := \mathbb{Q} \cap E$. For $\lambda > 0$, monotonicity and left-continuity give $\ell(\lambda) = \sup_{q \in Q,\, q < \lambda} \ell(q)$, and therefore
  \begin{equation*}
    \ell(\lambda) = \sup_{q \in Q} \ell(q) \mathbf{1}_{\{q < \lambda\}} \qquad \text{for all } \lambda \in E \,,
  \end{equation*}
  where both sides vanish for $\lambda = 0$. Each map $(\ell, \lambda) \mapsto \ell(q) \mathbf{1}_{\{q < \lambda\}}$ is measurable, and so is their countable supremum. For (b), the map $(x_1, \ldots, x_n) \mapsto \frac{1}{n+1}(\sum_{i=1}^n \delta_{x_i} + \delta_1)$ from $E^n$ to $\mathcal{P}(E)$ is continuous, and $\mathcal{R}$ is Borel measurable because its sublevel sets are closed. Hence for every $\lambda \in E$ the set $\Theta_\lambda$ of all $(\ell_1, \ldots, \ell_n) \in \mathcal{L}^n$ whose padded empirical measure at $\lambda$ has risk at most $\alpha$ is measurable. Since the set in \eqref{eq:direct-rule} is empty or an interval with left endpoint $0$, the rule $h$ defined by \eqref{eq:direct-rule} satisfies $\{h > a\} = \bigcup_{q \in Q,\, q > a} \Theta_q$ for $a \in [0,1)$, which is measurable.
\end{proof}

\section{Computation of the experiments}
\label[appendix]{sec:computation}
This appendix explains how we compute the risks in \cref{fig:excess-map,fig:sample-size} without simulation. We write $g := g_\theta$, $c_n := g(\frac{1}{n+1})$ and $L := L_{n+1}(\widehat{\lambda}_n)$ for the selected loss, and for $y \in \mathbb{R}$
\begin{equation*}
  M_n(y) := \max\Bigl\{m \in \{0, \ldots, n+1\} \Bigm| g\bigl(\tfrac{m}{n+1}\bigr) \leq y\Bigr\} \,, \qquad \max \emptyset := 0 \,.
\end{equation*}
The selected loss takes values in $\{0, \frac12, 1\}$, so by \eqref{eq:examples}
\begin{equation*}
  \mathcal{R}_g(\mathrm{Law}(L)) = \tfrac12\, g\bigl(\mathbb{P}(L \geq \tfrac12)\bigr) + \tfrac12\, g\bigl(\mathbb{P}(L = 1)\bigr) \,,
\end{equation*}
and it suffices to compute the two probabilities.

\paragraph{One population for all cases.}
Given $J = B$, every case has $S_{i,1} = S_{i,2}$, so its loss is $1$ if its score lies below $\lambda$ and $0$ otherwise. If $m - 1$ calibration scores lie below $\lambda$, the padded empirical measure puts mass $\frac{m}{n+1}$ on the loss $1$ and the rest on $0$, and its risk is $g(\frac{m}{n+1})$. As $\lambda$ increases, the rule passes the calibration scores in increasing order as long as this risk is at most $\alpha$. For $\alpha < 1$ it therefore selects the $M_n(\alpha)$-th smallest calibration score, or $\widehat{\lambda}_n = 0$ if $M_n(\alpha) = 0$, and this rank does not depend on the data. Given $J$, the $n+1$ scores are i.i.d.\ and continuous, so the score of the test case is equally likely to have each rank among them, and the test case misses both labels with probability $M_n(\alpha)/(n+1)$, as in split conformal prediction.

Given $J = A$, the rule first passes the scores $S_{i,1}$, each of which raises the loss of its case to $\frac12$. After $m - 1$ of them the padded risk is $\frac12 g(\frac{m}{n+1}) + \frac12 c_n$, so this stage ends at the $M_n(2\alpha - c_n)$-th smallest $S_{i,1}$. The rule passes all of them if and only if $\alpha \geq (1 + c_n)/2$. It then passes the scores $S_{i,2}$, and after $m - 1$ of them the padded risk is $\frac12 + \frac12 g(\frac{m}{n+1})$. The same rank argument gives
\begin{equation*}
  \begin{aligned}
    \mathbb{P}(L \geq \tfrac12 \mid J = A) &= \frac{M_n(2\alpha - c_n)}{n+1} \,, &\qquad \mathbb{P}(L = 1 \mid J = A) &= \frac{M_n(2\alpha - 1)}{n+1} \,, \\
    \mathbb{P}(L \geq \tfrac12 \mid J = B) &= \frac{M_n(\alpha)}{n+1} \,, &\qquad \mathbb{P}(L = 1 \mid J = B) &= \frac{M_n(\alpha)}{n+1} \,,
  \end{aligned}
\end{equation*}
and the unconditional probabilities are the averages over the two values of $J$. By the definition of $M_n$, the selected loss has risk at most $\alpha$ given $J = A$ and given $J = B$, for every $n$. As $n \to \infty$, $c_n \to 0$ and $M_n(y)/(n+1) \to g^{-1}(y)$, where $g^{-1}$ is the inverse of $g$, extended by $0$ below $0$ and by $1$ above $1$. The four probabilities therefore converge to $g^{-1}(2\alpha)$, $g^{-1}(2\alpha - 1)$, $g^{-1}(\alpha)$ and $g^{-1}(\alpha)$, which give the limits in \cref{fig:sample-size} and \cref{sec:interpretation}.

\paragraph{A population for each case.}
If every case draws its own population, the cases are i.i.d., and we take $\alpha = 0.2$ as in \cref{fig:sample-size}. Let $F(x) := \mathbb{P}(S_{i,1} < x)$, so that $F(x) = 3x$ for $x \in [0, 0.2]$. For $\lambda \leq 0.2$, a case has loss at least $\frac12$ if $S_{i,1} < \lambda$, and loss $1$ if, in addition, it comes from population $B$. Given $S_{i,1} = x < 0.2$, the case comes from population $B$ with probability $\frac16$, whatever $x$. Order the calibration cases with $S_{i,1} < 0.2$ by $S_{i,1}$, and let $B_j \sim \mathrm{Bin}(j, \frac16)$ be the number of cases from population $B$ among the first $j$ of them. After the rule has passed these $j$ cases, the padded risk is
\begin{equation*}
  r_j := \tfrac12\, g\bigl(\tfrac{j+1}{n+1}\bigr) + \tfrac12\, g\bigl(\tfrac{B_j + 1}{n+1}\bigr) \,,
\end{equation*}
which is nondecreasing in $j$. Let $T$ be the first $j$ with $r_j > \alpha$, and let $N \sim \mathrm{Bin}(n, 0.6)$ be the number of calibration cases with $S_{i,1} < 0.2$. If $T \leq N$, the rule selects the $T$-th smallest $S_{i,1}$, or $\widehat{\lambda}_n = 0$ if $T = 0$, and the test case has $\mathbb{P}(L \geq \frac12 \mid \widehat{\lambda}_n) = F(\widehat{\lambda}_n)$ and $\mathbb{P}(L = 1 \mid \widehat{\lambda}_n) = F(\widehat{\lambda}_n)/6$. We define $T$ from an i.i.d.\ sequence of populations that is independent of the scores. Since $g(1) = 1$, $r_n \geq \frac12 > \alpha$, so $T \leq n$. Let $U_{(T)}$ be the $T$-th smallest of the $n$ i.i.d.\ uniform random variables $F(S_{i,1})$, with $U_{(0)} := 0$. Since $T$ is independent of them, $\mathbb{E}[U_{(T)}] = \mathbb{E}[T]/(n+1)$, and $U_{(T)} = F(\widehat{\lambda}_n)$ on $\{T \leq N\}$. Since $r_j$ is nondecreasing, $T > j$ if and only if $r_j \leq \alpha$, and hence
\begin{equation*}
  \mathbb{P}(L \geq \tfrac12) = \frac{\mathbb{E}[T]}{n+1} \,, \qquad \mathbb{P}(L = 1) = \frac{\mathbb{E}[T]}{6(n+1)} \,, \qquad \mathbb{E}[T] = \sum_{j=0}^{n} \mathbb{P}\Bigl(B_j \leq M_n\bigl(2\alpha - g\bigl(\tfrac{j+1}{n+1}\bigr)\bigr) - 1\Bigr) \,,
\end{equation*}
up to the event $\{T > N\}$, on which the rule passes all cases with $S_{i,1} < 0.2$. This event changes each of the two probabilities by at most $\mathbb{P}(T > N)$. At $\alpha = 0.2$ and the sample sizes of \cref{fig:sample-size}, $\mathbb{P}(T > N) \leq 1.3 \cdot 10^{-16}$, and counting the event as the worst case raises the risk by less than $10^{-15}$.

\paragraph{Numerical evaluation.}
We evaluate $g$ with the regularized incomplete Beta function in double precision, find $M_n(y)$ by binary search in the increasing sequence $g(\frac{m}{n+1})$, $m = 0, \ldots, n+1$, and evaluate the binomial probabilities with their distribution functions. The inequality in the definition of $M_n$ is the inequality of the rule, and ties among scores have probability zero, so apart from the event $\{T > N\}$ above, the only errors are rounding errors. The sample sizes in \cref{fig:sample-size} are rounded to the nearest integer, and the first failure for $g_{180^\circ}$ reported in \cref{sec:experiments} comes from a scan of all $n$ from $4 \cdot 10^4$ to $3 \cdot 10^5$ in steps of $250$. The smallest positive excess risk in \cref{fig:excess-map} is $1.3 \cdot 10^{-6}$, so the counts of failing distortion functions in \cref{sec:experiments} hold for every tolerance below this value. The three non-convex angles without failure are $2^\circ$, $266^\circ$ and $268^\circ$. A simulation of the rule agrees with these formulas within two standard errors. It uses $20{,}000$ repetitions at $n = 100$ for one population at $(\theta, \alpha) = (40^\circ, 0.8)$, $(130^\circ, 0.5)$, $(220^\circ, 0.3)$ and $(315^\circ, 0.5)$, and $20{,}000$ and $6{,}000$ repetitions at $n = 100$ and $n = 1000$ for a population drawn for each case, at $\theta = 220^\circ$ and $\alpha = 0.2$.

\end{document}